\documentclass[10pt,twocolumn,letterpaper]{article}

\PassOptionsToPackage{table}{xcolor}
\usepackage[pagenumbers]{cvpr}

\newcommand{\meth}{\mbox{Q-HOP}\xspace}
\def\supmat{Sup.~Mat\xspace}

\newcommand{\myfirstpara}[1]{\noindent \textbf{#1:}}
\newcommand{\mypara}[1]{\vspace{0.2em} \myfirstpara{#1}}

\usepackage{adjustbox}
\usepackage{multicol,multirow}
\usepackage[table]{xcolor}
\usepackage{booktabs}   %
\usepackage{multirow}   %
\usepackage{stfloats}

\definecolor{cvprblue}{rgb}{0.21,0.49,0.74}
\newcommand{\venue}[2]{{\scriptsize\textcolor{cvprblue}{(#1\textbf{'#2})}}}
\usepackage[pagebackref,breaklinks,colorlinks,allcolors=cvprblue]{hyperref}

\def\confName{CVPR}
\def\confYear{2027}

\title{
\meth:
Query-Conditioned 3D Hand-Object Pose Estimation in \\Multi-Object Egocentric Scenes}

\author{Siddhant Bansal \quad Jiahe Zhao \quad Dima Damen\\
University of Bristol, United Kingdom\\
{\small\url{https://sid2697.github.io/q-hop}}
}

\begin{document}
\twocolumn[{%
\renewcommand\twocolumn[1][]{#1}%
\maketitle

\begin{center}
    \centering
    \includegraphics[width=\textwidth]{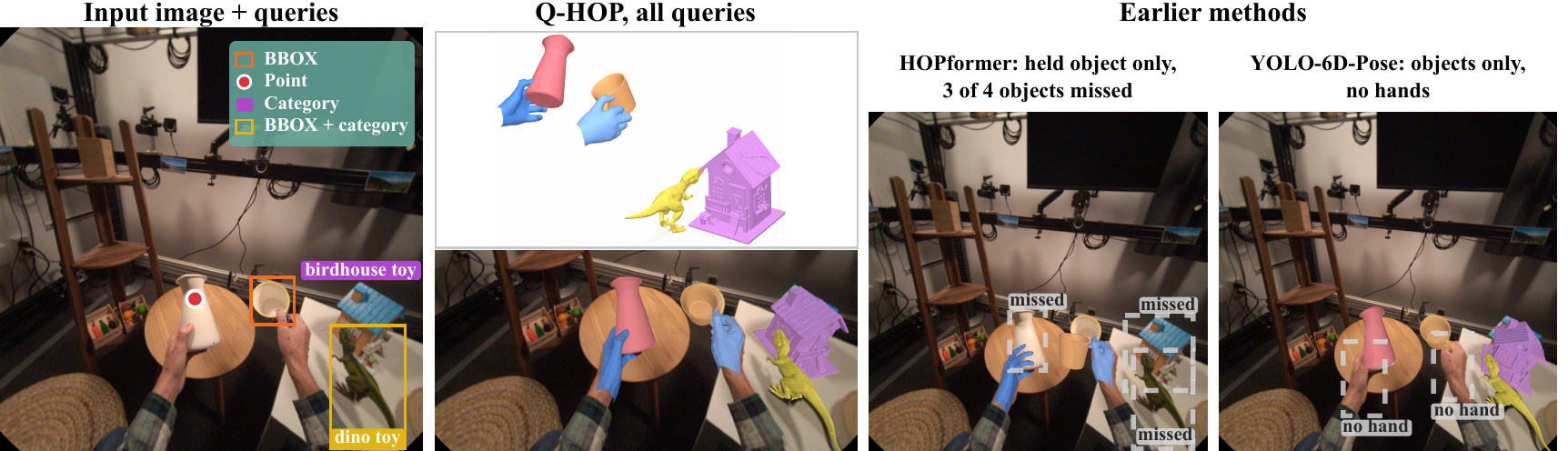}
    \vspace{-18pt}
    \captionof{figure}{\textbf{\meth estimates the 3D pose of both hands and multiple queried objects in the scene, using diverse query types.}
    Given an egocentric image and queries on objects (first column), 
    \meth estimates the pose of both the hands and all queried objects 
    (second column). %
    We compare \meth to earlier methods: hand-object pose estimation methods (\eg HOPformer~\cite{hopformer}) estimate \textit{a single object} in the hand; object-only methods (\eg YOLO-6D-Pose~\cite{maji2024yolo6d}) estimate poses for multiple objects but do \textit{not} estimate hand poses.
    }
    \label{fig:teaser}
\end{center}%
}]

\begin{abstract}
Estimating 3D poses of hands and objects in egocentric scenes is crucial for embodied agents. %
Egocentric views capture two hands and multiple objects: a few held, and others resting on surfaces until they are used.
However, existing hand-object methods estimate the hands and only one manipulated object (even if multiple objects are held).
We propose \meth, a Query-conditioned Hand-Object Pose estimator that, given an egocentric image and a query that selects an object, estimates the 3D pose of both hands and of the queried object, whether it is held or not-held.
Q-HOP is a transformer encoder-decoder architecture that conditions the image tokens on the hand and query tokens through cross-attention.
During training, we use multi-object scene losses that encourage contact for held objects and penalise contact otherwise.
On HOT3D, \meth achieves 55.9\% object SR@0.05 and reduces contact error from 20.4 to 9.9~mm compared with the strongest combined hand-object and object-pose baseline. 
On OakInk2, it reduces contact error from 23.9 to 7.7 mm.
Code and checkpoints are available from \href{https://sid2697.github.io/q-hop/}{https://sid2697.github.io/q-hop}.
\end{abstract}

\section{Introduction}
\label{sec:intro}
Everyday activities require coordination between our hands and surrounding objects.
Modelling these interactions is essential for assistive technologies such as smart glasses, which must understand what objects are held, how they are manipulated, and where other objects are located and how to use them.
This requires the 3D poses of both hands and all objects, held or not (\cref{fig:teaser}).
Towards this end, we aim to jointly recover the 3D poses of both hands, when visible, and all scene objects from a single egocentric image.

The task is challenging: there are multiple objects, often small, and occluded by the hands or by each other, and most of them are not in contact with the hands. %
Existing methods partially solve this task.
Hand-object methods~\cite{tekin2019ho,hasson2019joint,fan2023arctic,AbouZeid2023JointTransformer,hopformer} estimate hand pose and one manipulated object, given the canonical shape of that object, but
miss the other objects in the scene, including when multiple objects are held (as in~\cref{fig:teaser}).
On the other hand, multi-object pose estimation methods~\cite{labbe2020cosypose,liu2025gdrnpp,maji2024yolo6d,kuhn2026tinydetrpose} do not estimate hand pose.
Naively combining these two approaches is sub-optimal,
as we will demonstrate in our results.

In this paper, we propose to train an end-to-end network using queries that guide the model in selecting which objects to estimate poses for.
Queries have been successfully used in other tasks to guide the model's attention~\cite{kirillov2023segment,ravi2024sam,carion2026sam3,wang2025prompthmr}.
To this end, we propose \meth, a \underline{Q}uery-Conditioned \underline{H}and-\underline{O}bject \underline{P}ose estimator.
Given an image and a query that selects an object, out of a set of known object models, \meth estimates both hands and the rotation and metric translation of the queried object in the camera frame.
As shown in \cref{fig:teaser}, the query can be a bounding box, a point, a category, or a bounding box with its category. 
These match common sources of a query: a click (Point), a name (Category), a class-agnostic box (BBOX), and an object detector (BBOX with its Category).
To enable query-based pose estimation, motivated by~\cite{hopformer}, the decoder of \meth conditions the image tokens on both hand and query tokens through cross-attention.
We train \meth with losses that keep the hands in contact with held objects and penalises contact for other objects.
This is critical to correctly estimate all object poses: poses for held objects are dependent on hand pose, while objects in the background should not be impacted by the hand pose, even when a hand is visible in the image. %

To summarise, our contributions are:
\begin{enumerate}
    \item We propose \textbf{\meth}, a \textbf{query-conditioned} learning-based approach that regresses the 3D pose of visible hands and of a queried object, whether held or not-held.
    \item We propose \textbf{multi-object training} along with \textbf{multi-object scene losses} that keep the hands and held objects in contact and not-held objects away from the hands.
    \item We achieve \textbf{SOTA performance} on two multi-object egocentric datasets, HOT3D~\cite{banerjee2024hot3d} and OakInk2~\cite{OakInk2}, against SOTA object-pose and hand-object methods.
\end{enumerate}

\section{Related Work}
\label{sec:related}

\mypara{6D Object Pose Estimation}
Estimating the 3D rotation and translation of known objects from images has been widely studied~\cite{hinterstoisser2012model,brachmann2014learning,xiang2018posecnn,kehl2017ssd6d,labbe2020cosypose,Wang_2021_GDRN,liu2025gdrnpp}, typically evaluated on the established BOP benchmark~\cite{hodan2018bop,nguyen2024bop}.
Optimisation-based methods fit the object's CAD model to the image~\cite{hinterstoisser2012model,hodan2015detection,lowe2004distinctive,collet2011moped,drost2010model,brachmann2014learning,brachmann2016uncertainty},
while learning-based methods regress the pose from
RGB~\cite{xiang2018posecnn,kehl2017ssd6d,tekin2018singleshot,tremblay2018dope,zakharov2019dpod,hodan2020epos,Wang_2021_GDRN}.
Most learning-based methods use a detector first~\cite{ge2021yolox,maskrcnn}, and
then estimate each object's pose from a crop, with
dense correspondences~\cite{hodan2020epos,liu2025gdrnpp,wang2025hccepose},
iterative refinement against renderings~\cite{labbe2020cosypose,lipson2022coupled}, or
cascaded transformers~\cite{castro2023crt6d}.
One-stage methods estimate the poses of all objects in one pass, with
convolutional detectors~\cite{bukschat2020efficientpose,maji2024yolo6d,viviers2024yolov5sixd}
or with DETR-style set prediction~\cite{detr,amini2021t6ddirect,amini2022yolopose,periyasamy2024motpose,kuhn2026tinydetrpose,ha2026race6d}.
PoET~\cite{jantos2023poet} instead uses detector boxes as the queries of a
pose transformer.
Methods for unseen objects estimate the pose from CAD templates without
training on the target objects~\cite{labbe2022megapose,nguyen2024gigaPose,ornek2024foundpose,lin2023sam,caraffa2024freeze,wen2024foundationpose}.
However, as shown in \cref{fig:teaser}, these methods predict object poses only. %

\mypara{Hand-Object Pose Estimation}
Joint estimation of the 3D pose of hands and manipulated objects has been thoroughly explored~\cite{tekin2019ho,hasson2019joint,Hasson2020photometric,hasson2021towards,kwon2021h2o,fan2023arctic,dexycb,AbouZeid2023JointTransformer,zhu2025reconstructing}.
Optimisation-based methods fit hand and object models to image evidence with
contact and interaction terms~\cite{hasson2021towards,cao2021reconstructing,yang2021cpf,grady2021contactopt,patel2022learning,zhu2024grip}.
Learning-based methods fall into two groups: methods predicting one hand and one object~\cite{tekin2019ho,Hasson2020photometric,liu2021semi,tse2022collaborative,yang2022artiboost,wang2023dma,lin2023hflnet,qi2024hoisdf,wang2025unihope,yang2026genhoi} and methods for bimanual manipulations, predicting two hands (if visible) but only one object~\cite{keypoint_transformer,cho2023h2otr,ismayilzada2025qort,aboukhadra2023thornet,fan2023arctic,AbouZeid2023JointTransformer,fan2024benchmarks,hopformer}.
Keypoint Transformer~\cite{keypoint_transformer}
identifies hand and object keypoints. 
On ARCTIC~\cite{fan2023arctic}, ArcticNet-SF regresses bimanual MANO and an
articulated object pose from a ResNet backbone,
JointTransformer~\cite{AbouZeid2023JointTransformer} replaces it with
DINOv2~\cite{oquab2023dinov2},
UVHand and other entries of the HANDS'23
challenge~\cite{fan2024benchmarks} follow this setup. HOPformer~\cite{hopformer} similarly
conditions DINOv2 image tokens on WiLoR hand tokens by cross-attention.

To our knowledge, no prior learning-based model is capable of selecting which object to reconstruct and thus cannot reconstruct multiple objects. Additionally, they only focus on held objects. %
\meth utilises queries and adds multi-object scene losses that also apply to not-held objects.

\mypara{Promptable Perception}
Promptable models condition the estimation on input `prompts'. %
In 2D, SAM and its extensions~\cite{kirillov2023segment,kamath2021mdetr,liu2024groundingdino,jiang2024trex2,zang2022ovdetr,rana2023dynamite,zou2023seem,carion2026sam3} encode an image once and decode a mask for each point, box or mask prompt.
In 3D, prompts select the object whose shape, layout,
3D box
or part articulation
is estimated~\cite{sam3dteam2025sam3d3dfyimages,zhang2025detany3d,huang2026wilddet3d,zhan2024mono3dvg,werby2026queryart}.
For 6D object pose, methods use a reference image of an object as a prompt~\cite{fan2024pope,lee2025any6d,liu2025unopose,liu2025one2any,corsetti2024oryon}.
\meth is motivated by all these works that utilise prompts for specifying the object to be masked/reconstructed/estimated.
Notice that this prompt can be user-provided or the output of a detector.
Different from existing approaches, \meth predicts the camera-frame 6-DoF pose of the object's CAD model together with visible hands. We utilise a set of query types: a Point, Category, BBOX, or BBOX with its Category.

\begin{figure*}[t]
    \centering
    \includegraphics[width=\textwidth]{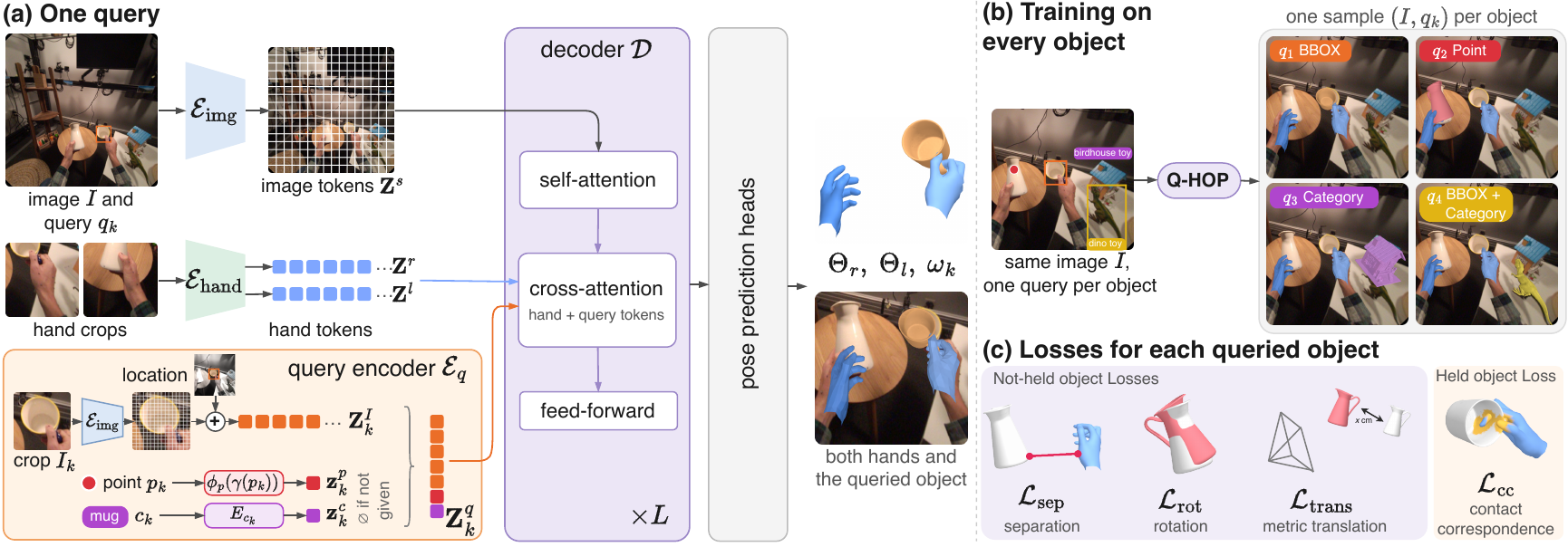}
    \caption{\textbf{\meth for query-conditioned hand-object pose estimation.}
    (a) Given an image $I$ and a query $q_k$, the query encoder $\mathcal{E}_{q}$ maps the query to BBOX, Point, and Category tokens, and fills the parts that the query does not give with learned null embeddings.
    An $L$-layer transformer decoder $\mathcal{D}$ conditions the image tokens on the hand and query tokens through cross-attention, and the pose prediction heads estimate both hands, if visible, and the pose of the queried object.
    (b) During training, every object of an image gives its own sample $(I, q_k)$, and \meth gives a separate prediction for each.
    (c) The losses described in \cref{sec:training_meth} supervise the queried object.
    }
    \vspace{-12pt}
    \label{fig:method}
\end{figure*}

\section{\meth: \underline{Q}uery-Conditioned \underline{H}and-\underline{O}bject \underline{P}ose Estimator}
\label{sec:method}

\subsection{Overview and Notations}
\label{sec:notations}
Given an egocentric image of a scene with hands interacting with several objects, 
we aim to jointly estimate the 3D pose of both hands (if visible) and the 3D poses of one or more objects in the scene, whether they are held with one or both hands or are resting elsewhere in the scene.

To this end, we propose \meth (\cref{fig:method}), which takes in an image and a query specifying an object of interest and 
estimates the pose of hands as well as the rotation and metric translation of the queried object in the camera frame, relative to a known canonical pose~\cite{fan2023arctic,hopformer}.

\mypara{Notations}
Let $I$ be an image with up to two hands ${h \in \{r, l\}}$, and $K$ objects $\{o_k\}_{k=1}^{K}$, where each object is an instance of one of $C$ known object models.
A query $q_k$ refers to the object $o_k$ whose pose $\omega_k = \{R_k, T_k\}$ is to be estimated.
$R_k$ is the rotation regressed as the continuous 6D representation~\cite{rotation_6d} and $T_k \in \mathbb{R}^{3}$ is metric translation in the camera frame.
Applying $\omega_k$ to the object's model
$c_k$ gives the object mesh $O_{c_k}(\omega_k) \in \mathbb{R}^{|V_{c_k}| \times 3}$ with $|V_{c_k}|$ vertices.
For each query, along with the object, \meth predicts both the hands
described by $\Theta_h = \{\theta_h, \beta_h, T_h\}$: the MANO~\cite{MANO:SIGGRAPHASIA:2017} pose $\theta_h \in \mathbb{R}^{48}$, 
the shape $\beta_h \in \mathbb{R}^{10}$, and the translation $T_h \in \mathbb{R}^{3}$ in the camera frame.
Together, they give the hand mesh $H(\Theta_h) \in \mathbb{R}^{778 \times 3}$.

\subsection{Query-Conditioned Pose Estimation}
\label{sec:query_encoding}

Predicting poses for multiple objects first requires isolating the objects.
For this, we use a query on an image $(I, q_k)$ to estimate an object's pose as well as the hand poses $(\Theta_r, \Theta_l, \omega_k)$.
As shown in \cref{fig:method}b, every valid object in an image, held or not-held, is a training sample.
We next explain query types, their encoding (\cref{sec:query_types}) and conditioning (\cref{sec:query_conditioning}), and training \meth (\cref{sec:training_meth}).

\subsubsection{Encoding Queries}
\label{sec:query_types}
The query $q_k$ tells \meth which object to estimate the pose for.
Motivated by promptable segmentation~\cite{kirillov2023segment} and open-vocabulary detection~\cite{zang2022ovdetr}, we use four query types.
The \textbf{Point} query gives a point $p_k \in \mathbb{R}^2$ located within the object in the image.
The \textbf{Category} query gives $c_k \in \{1, \dots, C\}$, which specifies 
the object without locating it. %
The \textbf{BBOX} query $b_k \in \mathbb{R}^4$ gives the location of the object, and thus its appearance through the crop $I_k$ of the image using $b_k$.
The \textbf{BBOX with its Category} $(b_k, c_k)$ combines the two, as given by a closed-vocabulary object detector~\cite{maskrcnn,ge2021yolox,detr}.
Next, we explain how we encode each of
these four common query types above by the query encoder $\mathcal{E}_{q}$ in \meth. %

\mypara{BBOX tokens} An image crop $I_k$ is obtained using the input BBOX $b_k$. 
As shown in \cref{fig:method}a, the image encoder $\mathcal{E}_{\text{img}}$ maps the crop to a grid of $N$ features, which a linear layer $W$ projects to the token dimension $D$ of decoder $\mathcal{D}$:
$
    [\mathbf{f}_{k,1}; \dots; \mathbf{f}_{k,N}] = W\, (\mathcal{E}_{\text{img}}(I_k)).
$
Cropping and resizing discards where the window lies in the image, so without its location, a small object close to the camera and a large object far from it can give the same crop.
We therefore add an encoding of the centre $g_{k,j} \in \mathbb{R}^{2}$ of each BBOX token in full-image coordinates normalised to $[-1, 1]^2$, and a learned type embedding $\mathbf{e}^{I}$, which tells the decoder the token type, as in~\cite{kirillov2023segment}:
\begin{equation}
    \mathbf{z}^{I}_{k,j} = \mathrm{LN}\big(\mathbf{f}_{k,j} + \phi_g(\gamma(g_{k,j})) + \mathbf{e}^{I}\big),
\end{equation}
where $\mathrm{LN}$ is layer normalisation, $\phi_g$ is a learned affine projection, and $\gamma$ is the sinusoidal encoding~\cite{mildenhall2020nerf}
of a 2D point.
The $N$ BBOX tokens form $\mathbf{Z}^{I}_k = [\mathbf{z}^{I}_{k,1}; \dots; \mathbf{z}^{I}_{k,N}]$.
When the query has no BBOX, each of the $N$ tokens is $\mathrm{LN}(\mathbf{e}^{I})$, which tells \meth{} that there is no crop.

\mypara{Point token}
We normalise $p_k$ to $[-1, 1]^2$, apply sinusoidal encoding $\gamma$ and learned affine projection $\phi_{p}$ along with a learned type embedding $\mathbf{e}^p$:
$
    \mathbf{z}^{p}_k = \mathrm{LN}\big(\phi_p(\gamma(p_k)) + \mathbf{e}^{p}\big).
$
Without a point query, a null point type embedding $\mathbf{e}^{p}_{\varnothing}$ is used: $\mathbf{z}^{p}_k = \mathrm{LN}(\mathbf{e}^{p}_{\varnothing})$.

\mypara{Category token}
A learned table $E \in \mathbb{R}^{(C+1) \times D}$ holds one row per object category and one extra row $E_{\varnothing}$. We project ${\mathbf{z}^{c}_k = \mathrm{LN}\big(E_{c_k} + \mathbf{e}^{c}\big)}$.
With no category, $\mathbf{z}^{c}_k = \mathrm{LN}\big(E_{\varnothing} + \mathbf{e}^{c}_{\varnothing}\big)$.
Here $\mathbf{e}^{c}$ is a learned type embedding for Category when it is provided and $\mathbf{e}^{c}_{\varnothing}$ when it is not provided.

The query embedding $\mathcal{E}_{q}$ then combines all three query types to a query token:
\begin{equation}
    \mathbf{Z}^{q}_k = \mathcal{E}_{q}(q_k, I) = \big[\,\mathbf{Z}^{I}_k;\ \mathbf{z}^{p}_k;\ \mathbf{z}^{c}_k\,\big] \in \mathbb{R}^{(N+2) \times D}.
\end{equation}
$\mathbf{Z}^{q}_k$ always has $N+2$ tokens. When a certain query type is not provided, its null embedding is used.

\subsubsection{Query Conditioning}
\label{sec:query_conditioning}
As shown in \cref{fig:method}a, the image encoder gives the image tokens $\mathbf{Z}^{s} = W\, (\mathcal{E}_{\text{img}}(I))$, while the hand encoder gives the hand tokens for both hands $\mathbf{Z}^{h} = W_{\text{hand}}\, (\mathcal{E}_{\text{hand}}(I^{h}))$, $h \in \{l, r\}$, with a learned projection $W_{\text{hand}}$.
Motivated by HOPformer~\cite{hopformer}, where conditioning on hand tokens made the object pose robust to occlusion for in-hand objects, we condition image tokens 
on hand and query tokens through cross-attention:
\begin{equation}
    \mathbf{Y}_k = \mathcal{D}\big(\mathbf{Z}^{s};\, [ \mathbf{Z}^{q}_k, \mathbf{Z}^{l}, \mathbf{Z}^{r}]\big).
\end{equation}
$\mathbf{Y}_k$ is reduced to a fixed number of output tokens, from which regression heads predict $\Theta_r$, $\Theta_l$, and $\omega_k$.

Only $\mathbf{Z}^{q}_k$ depends on the query, so for an image with several queries, $\mathbf{Z}^{s}$ and $\mathbf{Z}^{h}$ are computed once and shared, and the decoder runs on all queries as one batch, which estimates the pose of \textit{all} queried objects in the image.

\subsection{Training \meth}
\label{sec:training_meth}

For a queried object $o_k$, let $\mathbf{v}^{h}_i$ be the $i^{th}$ vertex
of the predicted hand mesh $H(\Theta_h)$ and $\mathbf{x}_j$ the $j^{th}$ vertex of the predicted object mesh $O_{c_k}(\omega_k)$, with $\hat{\mathbf{v}}^{h}_i$ and $\hat{\mathbf{x}}_j$ their ground truth.
For each hand vertex, $\nu(i)$ is the nearest object vertex and $d^{h}_i = \lVert \hat{\mathbf{x}}_{\nu(i)} - \hat{\mathbf{v}}^{h}_i \rVert$ its ground-truth distance.

To enable \meth to utilise any combination of queries during test time, while training we provide it with various query combinations through sampling.
We combine various queries with varying probabilities (details in \supmat).

We utilise losses from previous hand-object pose estimation models~\cite{fan2023arctic,hopformer,AbouZeid2023JointTransformer}.
However, all these losses assume that objects are held in the hands and thus focus on pulling objects towards hands and pushing them to avoid penetration. These losses are irrelevant for not-held objects.
We propose losses that generalise to both held and not-held objects next.

\subsubsection{Losses for Not-Held Objects}
\mypara{Separation Loss}
Contrary to repulsion loss~\cite{hasson2019joint,zhu2025reconstructing} which only penalises when a hand penetrates a held object,
this loss 
penalises when a hand is predicted closer than the ground truth distance to an object it is not in contact with (\cref{fig:method}c).
For a hand $h$ that does not hold the queried object, let $\delta^{h}_i = \min_j \lVert \mathbf{v}^{h}_i - \mathbf{x}_j \rVert$ be the predicted distance of hand vertex $i$ to the object.
We penalise vertices that are closer than their ground-truth distance,
$
    u^{h}_i = \max\big(0,\ \min(d^{h}_i, m) - \epsilon - \delta^{h}_i\big),
$
where $m$ limits the required distance, so a hand far from the object only needs to stay at least $m - \epsilon$ away, and the margin $\epsilon$ allows small errors. %
The loss averages the largest violations per hand,
\begin{equation}
    \mathcal{L}_{\text{sep}} = \sum_{h \in \mathcal{H}_k} \frac{1}{K_{\text{sep}}} \sum_{i \in \mathrm{top}_{K_{\text{sep}}}(u^{h})} u^{h}_i,
\end{equation}
where $\mathcal{H}_k$ is the set of hands that do not hold $o_k$ and $\mathrm{top}_{K_{\text{sep}}}(u^{h})$ are the $K_{\text{sep}}$ vertices of hand $h$ with the largest $u^{h}_i$.
We use only the $K_\text{sep}$ closest hand vertices, since a wrong contact usually involves only a few vertices and an average over the whole hand would lower the loss.

\begin{figure*}[t]
    \centering
    \includegraphics[width=\textwidth]{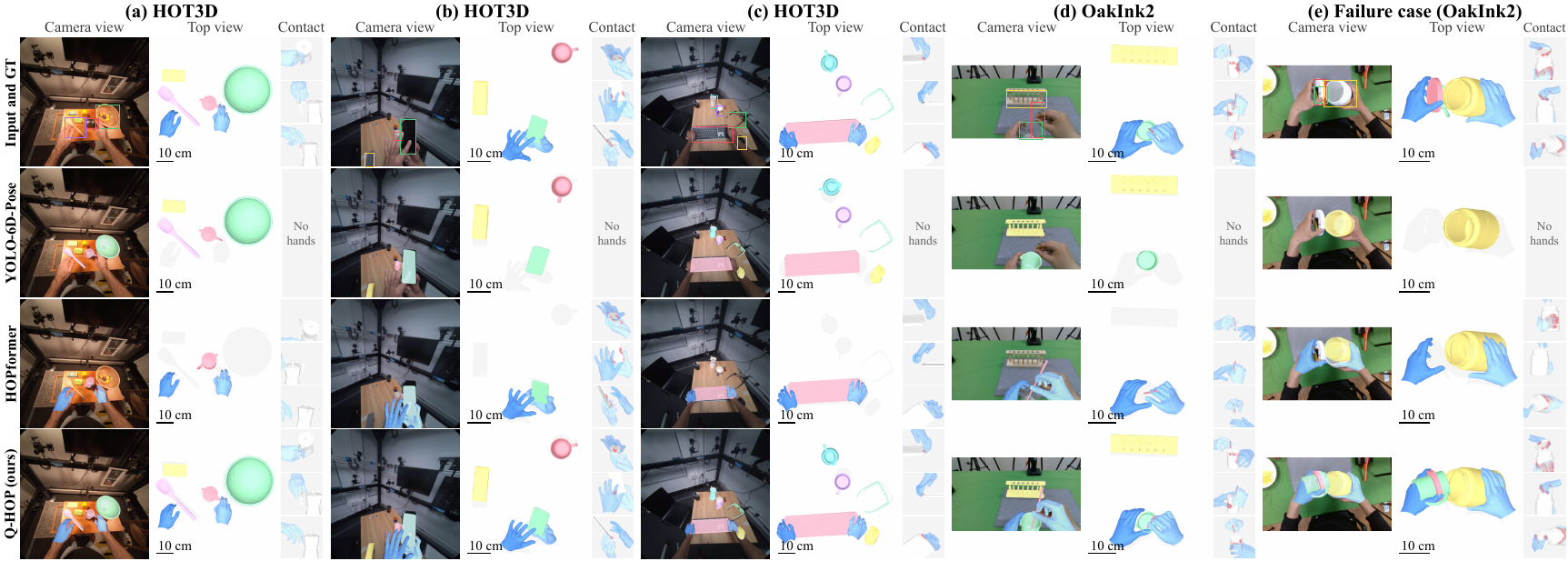}
    \caption{\textbf{Qualitative Results.}
    The first row shows the input image with GT meshes from a top view along with BBOX queries.
    The rows below show predictions from YOLO-6D-Pose~\cite{maji2024yolo6d} and HOPformer~\cite{hopformer} with GT shown as grey meshes.
    (a-d) \meth gets superior poses for queried objects and visible hands.
    (e) Failure case: \meth due to severe occlusion incorrectly places the not-held object.
    }
    \vspace{-12pt}
    \label{fig:qualitative}
\end{figure*}

\mypara{Rotation and Metric Translation Losses}
We adapt the symmetry-aware point-matching loss~\cite{xiang2018posecnn, Wang_2021_GDRN}.
Let $\mathbf{s}_n$
be surface points of the canonical model of $c_k$, $\mathbf{R}_k$ and $\hat{\mathbf{R}}_k$ the predicted and ground-truth rotation matrices, and $\mathcal{S}_k$ the set of rotations that leave the object looking the same (\eg a bowl along its vertical axis), including no rotation.
Then
\begin{equation}
    \mathcal{L}_{\text{rot}} = \min_{\mathbf{A} \in \mathcal{S}_k} \frac{1}{N_s\, \Delta(c_k)} \sum_{n=1}^{N_s} \big\lVert \mathbf{R}_k \mathbf{s}_n - \hat{\mathbf{R}}_k \mathbf{A}\, \mathbf{s}_n \big\rVert,
\end{equation}
where $\Delta(c_k)$ is the object diameter.
Unlike~\cite{Wang_2021_GDRN}, we measure the 3D distance of each point rather than summing per-coordinate errors, and divide it by the object diameter, so that the error is relative to the object size.

For the translation, the weak-perspective camera~\cite{kanazawaHMR18} used in~\cite{fan2023arctic} with focal length $f$ and image size $S$ sees the depth $z$ only through the scale $2f/(S\,z)$, so far objects receive small gradients.
To fix this, we supervise the metric translation of the object centre directly,
\begin{equation}
    \mathcal{L}_{\text{trans}} = \frac{1}{3} \sum_{a \in \{x, y, z\}} \rho_{\eta_t}\big(\lvert t_{k,a} - \hat{t}_{k,a} \rvert\big),
\end{equation}
where $t_{k,a}$ and $\hat{t}_{k,a}$ are the $a$-th coordinates of the predicted and ground-truth centres of the object $o_k$ in the camera frame, and $\rho_{\eta_t}$ is the smooth-L1 function with threshold $\eta_t$.

\subsubsection{Loss for Held Objects}
\mypara{Contact Correspondence Loss}
We propose this loss term for held objects to further improve their pose.
Previous works use attraction losses~\cite{hasson2019joint} or contact deviation~\cite{fan2023arctic} which pull the contact vertices together, however, these losses attempt to minimise the distance between contact vertices towards zero, as opposed to matching with ground-truth distances.
Instead, contact correspondence loss encourages predicted hand-to-object displacement to match the ground-truth, ensuring that the right part of the object touches the correct vertices of the hand (\cref{fig:method}c).
For hand vertices within $\tau$ of the object, $\mathcal{C}^{h} = \{ i : d^{h}_i \le \tau \}$, the displacement error is
$
    \mathbf{r}^{h}_i = \big(\mathbf{x}_{\nu(i)} - \mathbf{v}^{h}_i\big) - \big(\hat{\mathbf{x}}_{\nu(i)} - \hat{\mathbf{v}}^{h}_i\big),
$
and the hand-to-object term is the weighted mean:
\begin{equation}
    \mathcal{L}^{h \to o}_{\text{cc}} = \frac{\sum_{i \in \mathcal{C}^{h}} w_i\, \rho_{\eta_c}\big(\lVert \mathbf{r}^{h}_i \rVert\big)}{\sum_{i \in \mathcal{C}^{h}} w_i},
\end{equation}
where $w_i = \exp\big(-d^{h}_i / \sigma\big)$ gives higher weight to the vertices closest to the object, with $\sigma$ setting how fast the weight decays with the ground-truth distance, and $\eta_c$ is the smooth-L1 threshold for contact. 
The object-to-hand term $\mathcal{L}^{o \to h}_{\text{cc}}$ is defined similarly, pairing each object vertex with its nearest ground-truth hand vertex, and constrains which part of the object is in contact.
For each hand, $\mathcal{L}_{\text{cc}}$ averages the two terms and the two hands are summed.

In summary, a query selects which object \meth estimates, held or not-held, from a single model, and the multi-object scene losses keep the hands in contact with held objects and away from not-held objects.

\section{Experiments}

\subsection{Implementation Details}
\label{sec:implementation}
We use DINOv2 ViT-G/14~\cite{oquab2023dinov2} as the image encoder $\mathcal{E}_{\text{img}}$ and the ViT of WiLoR~\cite{Potamias_2025_CVPR_wilor} as the hand encoder $\mathcal{E}_{\text{hand}}$.
$\mathcal{E}_{\text{img}}$ encodes the image and the object crop at $224 \times 224$ into $N = 256$ tokens each, and $\mathcal{E}_{\text{hand}}$ encodes each $256 \times 256$ hand crop into $210$ tokens.
The decoder $\mathcal{D}$ has $L=12$ layers with token dimension $D = 512$.
We initialise the hand encoder and the decoder from HOPformer~\cite{hopformer} trained on the egocentric split of ARCTIC~\cite{fan2023arctic}, and the query encoder randomly.
All parameters are trained, 
we use the AdamW optimiser~\cite{Loshchilov2017DecoupledWD} with a learning rate of $3 \times 10^{-5}$, a $5\%$ linear warm-up and cosine decay, and a batch of $192$ samples across $4$ NVIDIA GH200 GPUs for $25$ epochs.

On one NVIDIA GH200 GPU, one forward pass takes $94.3$ ms for a single BBOX query.
Additional queries on the same image require $19.6$ ms on average through batching (tested on up to $6$ queries, the maximum per image in HOT3D~\cite{banerjee2024hot3d}).
Additional details are in the \supmat.

\begin{table*}[t]
    \centering
    \caption{\textbf{Results on HOT3D.}
    Owing to the proposed losses, query conditioning, and multi-object training, \meth outperforms the closest learned baseline on CDev, MRRPE\textsubscript{\textit{r/o}}, MDev, and SR@0.05 by a large margin.
    \meth and the object-pose methods receive the ground-truth box of each object, except the rows marked $^\dagger$, which use their own detectors; $-$: not reported;
    \textbf{Bold}: best; \underline{underline}: second best among the learned methods. 
    COP, CHP, and PCP predict a constant pose, so their motion metrics are not reported
    }
    \vspace{-6pt}
    \begin{adjustbox}{width=\textwidth}
    \begin{tabular}{lccccccccc}
        \toprule
        \multirow{2}{*}{Method} & \multicolumn{3}{c}{Contact and Relative Positions} & \multicolumn{3}{c}{Motion} & Hand & \multicolumn{2}{c}{Object} \\
        \cmidrule(lr){2-4}\cmidrule(lr){5-7}\cmidrule(lr){8-8}\cmidrule(l){9-10}
        & CDev [$mm$] \ensuremath{\downarrow} & MRRPE$_{r/l}$ [$mm$] \ensuremath{\downarrow} & MRRPE$_{r/o}$ [$mm$] \ensuremath{\downarrow} & MDev [$mm$] \ensuremath{\downarrow} & ACC$_h$ \ensuremath{\downarrow} & ACC$_o$ \ensuremath{\downarrow} & MPJPE [$mm$] \ensuremath{\downarrow} & SR@0.05 [\%] \ensuremath{\uparrow} & SR@0.1 [\%] \ensuremath{\uparrow} \\
        \midrule
        \multicolumn{10}{@{}l}{\textbf{Image-Free Baselines}} \\
        Constant object pose (COP)
            & $97.1$ & $135.3$ & $337.4$
            & $-$ & $-$ & $-$
            & $54.1$
            & $4.5$ & $13.9$ \\
        Per-class constant pose (PCP)
            & $122.1$ & $135.3$ & $337.7$
            & $-$ & $-$ & $-$
            & $54.1$
            & $5.5$ & $16.2$ \\
        Random rotation (RR)
            & $158.1$ & $135.3$ & $359.3$
            & $101.3$ & $-$ & $32.4$
            & $54.1$
            & $0.9$ & $3.4$ \\
        Obj Centre + PCP Rot
            & $188.6$ & $135.3$ & $219.4$
            & $9.6$ & $-$ & $-$
            & $54.1$
            & $5.5$ & $16.2$ \\
        \midrule
        \multicolumn{10}{@{}l}{\textbf{Object-Pose Methods + WiLoR~\cite{Potamias_2025_CVPR_wilor}}} \\
        CosyPose~\cite{labbe2020cosypose} \venue{ECCV}{20}
            & $40.7$ & $48.4$ & $71.9$
            & $15.9$ & $1.2$ & $1.5$
            & $\mathbf{10.1}$
            & $23.0$ & $37.6$ \\
        MegaPose~\cite{labbe2022megapose} \venue{CoRL}{22} (zero-shot)
            & $56.9$ & $48.4$ & $105.2$
            & $47.8$ & $1.2$ & $11.5$
            & $\mathbf{10.1}$
            & $32.1$ & $38.3$ \\
        PoET~\cite{jantos2023poet} \venue{CoRL}{23}
            & $38.0$ & $48.4$ & $62.2$
            & $17.1$ & $1.2$ & $2.1$
            & $\mathbf{10.1}$
            & $19.6$ & $34.6$ \\
        YOLO-6D-Pose$^\dagger$~\cite{maji2024yolo6d} \venue{3DV}{24}
            & $44.2$ & $48.4$ & $86.0$
            & $19.2$ & $1.2$ & $-$
            & $\mathbf{10.1}$
            & $\underline{44.3}$ & $57.4$ \\
        GDRNPP~\cite{liu2025gdrnpp} \venue{TPAMI}{25}
            & $34.3$ & $48.4$ & $61.2$
            & $12.0$ & $1.2$ & $\underline{1.3}$
            & $\mathbf{10.1}$
            & $40.8$ & $\underline{61.4}$ \\
        TinyDETR-Pose$^\dagger$~\cite{kuhn2026tinydetrpose} \venue{ECCVW}{26}
            & $123.1$ & $48.4$ & $219.1$
            & $30.6$ & $1.2$ & $-$
            & $\mathbf{10.1}$
            & $7.7$ & $14.8$ \\
        \midrule
        \multicolumn{10}{@{}l}{\textbf{Hand-Object Pose Methods}} \\
        KeypointTransformer~\cite{keypoint_transformer} \venue{CVPR}{22}
            & $-$ & $25.4$ & $-$
            & $\underline{10.6}$ & $1.2$ & $1.8$
            & $14.6$
            & $8.7$ & $21.5$ \\
        ArcticNet-SF~\cite{fan2023arctic} \venue{CVPR}{23}
            & $45.2$ & $89.0$ & $156.8$
            & $20.2$ & $3.3$ & $2.2$
            & $42.3$
            & $5.4$ & $15.8$ \\
        JointTransformer~\cite{AbouZeid2023JointTransformer} \venue{ICCVW}{23}
            & $39.1$ & $41.2$ & $139.6$
            & $15.3$ & $1.6$ & $2.6$
            & $19.4$
            & $5.9$ & $17.1$ \\
        UVHand~\cite{fan2024benchmarks} \venue{ECCVW}{24}
            & $45.9$ & $41.1$ & $138.6$
            & $21.0$ & $2.8$ & $3.6$
            & $27.8$
            & $6.3$ & $17.2$ \\
        HOPformer~\cite{hopformer} \venue{ECCV}{26}
            & $20.9$ & $\underline{25.1}$ & $127.9$
            & $10.7$ & $\underline{1.0}$ & $1.7$
            & $11.9$
            & $9.7$ & $22.6$ \\
        \midrule
        \multicolumn{10}{@{}l}{\textbf{Object-Pose + Hand-Object Pose Methods}} \\
        YOLO-6D-Pose$^\dagger$~\cite{maji2024yolo6d} + HOPformer~\cite{hopformer} 
            & $\underline{20.4}$ & $\underline{25.1}$ & $62.3$
            & $11.7$ & $\underline{1.0}$ & $2.2$
            & $11.9$
            & $38.7$ & $52.5$ \\
        GDRNPP~\cite{liu2025gdrnpp} + HOPformer~\cite{hopformer}
            & $\underline{20.4}$ & $\underline{25.1}$ & $\underline{40.0}$
            & $11.7$ & $\underline{1.0}$ & $1.8$
            & $11.9$
            & $37.0$ & $56.8$ \\
        \midrule
        \rowcolor{gray!8}
        \meth (\textit{ours})
            & $\mathbf{9.9}$ & $\mathbf{19.0}$ & $\mathbf{34.0}$
            & $\mathbf{5.5}$ & $\mathbf{0.8}$ & $\mathbf{1.1}$
            & $\underline{10.3}$
            & $\mathbf{55.9}$ & $\mathbf{66.8}$ \\
        \bottomrule
    \end{tabular}
    \end{adjustbox}
    \vspace{-12pt}
    \label{tab:all_object_results}
\end{table*}

\subsection{Datasets and Evaluation Metrics}
\label{sec:dataset}

\mypara{HOT3D~\cite{banerjee2024hot3d}}
This dataset captures hands manipulating $33$ scanned objects in pick-up, manipulate and put-down actions and in scenarios resembling kitchen and office activities, with 3D hand and object poses from a motion-capture system and the models of all $33$ objects.
We use $104$ RGB recordings with released ground truth, captured using Aria glasses~\cite{engel2023projectarianewtool} by $7$ subjects.
We split them at the sequence level into $82$ training, $11$ validation, and $11$ test sequences.

\mypara{OakInk2~\cite{OakInk2}}
This dataset captures bimanual hand-object manipulation for daily tasks with 
3D hand-object pose annotations.
We use the egocentric view of all $627$ sequences, with the official sequence-level split into $431$ training, $39$ validation, and $157$ test sequences.
Its $75$ objects are annotated as $106$ rigid bodies with 
some objects annotated as separate parts, \eg a bottle cap and its body.

Following~\cite{fan2023arctic,hopformer} we report six 
metrics quantifying motion, hand and object pose, contact and relative positions.
\begin{enumerate*}
    \item \textbf{CDev} in \textit{mm}: Average distance between hand-object \mbox{in-contact} vertices.
    \item \textbf{MRRPE\textsubscript{\textit{rl/ro}}} in \textit{mm}: Root translation error for hand-hand and hand-object.
    \item \textbf{MDev} in \textit{mm}: Motion disagreement of vertices during stable contact across consecutive frames.
    \item \textbf{ACC\textsubscript{\textit{h/o}}} in \textit{m/s$^2$}: Acceleration error of hand/object vertices.
    \item \textbf{MPJPE} in \textit{mm}: Mean per-joint position error over $21$ MANO joints.
    \item \textbf{SR@$\alpha$}: Fraction of root-aligned object vertices within $\alpha\times$ of the object's diameter.
\end{enumerate*}
Additional details on metrics are in the \supmat.

\subsection{Baselines}
\label{sec:baselines}

\mypara{Image-free Baselines} These baselines do not use an image as input, offering naive baselines that showcase the complexity of the task:
\begin{enumerate*}
\item \textbf{Constant Object Pose~(COP)} calculates the geometric median position and pose for all objects in the training set from the ground truth, and uses this median as the estimate for all objects in the test set. This measures the diversity of locations and poses for objects in the dataset.
    \item \textbf{Constant Hand Pose (CHP)} predicts constant posed hands for all samples.
    Here we use the median hand shape/pose from ground-truth. %
    The right wrist is placed at the geometric median of all training right-wrist positions, and the left at the median right-to-left wrist offset from it.
    \item \textbf{Per-class Constant Pose (PCP)} computes the COP pose and placement separately for each class.
    \item \textbf{Random Rotation (RR)} predicts a rotation drawn uniformly from SO($3$) with the class translation of PCP.
    \item \textbf{Obj Centre + PCP Rot} places the object at the centre of the BBOX in the image at a typical depth with the PCP rotation of its class.
\end{enumerate*}
Note that COP, PCP, and CHP predict constant pose over time; thus, we report no motion metrics for these baselines.

\mypara{Object-Pose Methods} We evaluate approaches that estimate the 6D pose of multiple objects in an image, without estimating hand poses.
For evaluation, we predict hands using 3D hand pose predictor WiLoR~\cite{Potamias_2025_CVPR_wilor}.
\begin{enumerate*}
    \item \textbf{CosyPose}~\cite{labbe2020cosypose} uses a Mask R-CNN detector~\cite{maskrcnn} followed by render-and-compare coarse and fine refinement networks.
    \item \textbf{MegaPose}~\cite{labbe2022megapose} uses a CAD model, given the GT BBOX and category.
    \item \textbf{PoET}~\cite{jantos2023poet} uses detector boxes with a transformer.
    \item \textbf{YOLO-6D-Pose}~\cite{maji2024yolo6d} uses a one-stage pipeline with its own detector.
    \item \textbf{GDRNPP}~\cite{liu2025gdrnpp} uses a YOLOX~\cite{ge2021yolox} detector followed by a class-aware pose network.
    \item \textbf{TinyDETR-Pose}~\cite{kuhn2026tinydetrpose} is a DETR-style~\cite{detr} predictor.
\end{enumerate*}

\mypara{Hand-Object Pose Methods}
Prior works on hand-object pose estimation predict the pose of both hands and one held object from an image, and are typically evaluated on datasets where this assumption is satisfied, \eg ARCTIC~\cite{fan2023arctic}, we test them on multi-object datasets~\cite{banerjee2024hot3d,OakInk2}.
As these methods predict a single object, on all other objects we use Obj Centre + PCP Rot's pose.
We evaluate \textbf{KeypointTransformer}~\cite{keypoint_transformer}, \textbf{ArcticNet-SF}~\cite{fan2023arctic}, \textbf{JointTransformer}~\cite{AbouZeid2023JointTransformer}, and the current SOTA \textbf{HOPformer}~\cite{hopformer}.

\begin{table*}[t]
    \centering
    \caption{\textbf{Results on OakInk2.}
    \meth outperforms the closest learned baseline, HOPformer, on CDev, MRRPE\textsubscript{\textit{r/o}}, and SR@0.05 by a large margin.
    \meth receives the ground-truth box of each object; the row marked $^\dagger$ uses its own detections; $-$: not reported;
    \textbf{Bold}: best; \underline{underline}: second best among the learned methods.
    COP, CHP, and PCP predict a constant pose, so their motion metrics are not reported
    }
    \vspace{-6pt}
    \begin{adjustbox}{width=\textwidth}
    \begin{tabular}{lccccccccc}
        \toprule
        \multirow{2}{*}{Method} & \multicolumn{3}{c}{Contact and Relative Positions} & \multicolumn{3}{c}{Motion} & Hand & \multicolumn{2}{c}{Object} \\
        \cmidrule(lr){2-4}\cmidrule(lr){5-7}\cmidrule(lr){8-8}\cmidrule(l){9-10}
        & CDev [$mm$] \ensuremath{\downarrow} & MRRPE$_{r/l}$ [$mm$] \ensuremath{\downarrow} & MRRPE$_{r/o}$ [$mm$] \ensuremath{\downarrow} & MDev [$mm$] \ensuremath{\downarrow} & ACC$_h$ \ensuremath{\downarrow} & ACC$_o$ \ensuremath{\downarrow} & MPJPE [$mm$] \ensuremath{\downarrow} & SR@0.05 [\%] \ensuremath{\uparrow} & SR@0.1 [\%] \ensuremath{\uparrow} \\
        \midrule
        \multicolumn{10}{@{}l}{\textbf{Image-Free Baselines}} \\
        Constant object pose (COP)
            & $86.2$ & $124.9$ & $226.5$
            & $-$ & $-$ & $-$
            & $44.2$
            & $2.8$ & $8.5$ \\
        Per-class constant pose (PCP)
            & $78.5$ & $124.9$ & $214.6$
            & $-$ & $-$ & $-$
            & $44.2$
            & $14.1$ & $30.6$ \\
        Random rotation (RR)
            & $87.0$ & $124.9$ & $220.9$
            & $89.3$ & $-$ & $33.6$
            & $44.2$
            & $1.6$ & $5.3$ \\
        Obj Centre + PCP Rot
            & $101.4$ & $124.9$ & $153.8$
            & $2.6$ & $-$ & $-$
            & $44.2$
            & $14.1$ & $30.6$ \\
        \midrule
        \multicolumn{10}{@{}l}{\textbf{Object-Pose Method + WiLoR~\cite{Potamias_2025_CVPR_wilor}}} \\
        YOLO-6D-Pose$^\dagger$~\cite{maji2024yolo6d}
            & $50.2$ & $45.4$ & $82.2$
            & $11.7$ & $1.1$ & $-$
            & $23.0$
            & $\mathbf{58.4}$ & $\underline{69.9}$ \\
        \addlinespace[3pt]
        \midrule
        \multicolumn{10}{@{}l}{\textbf{Hand-Object Pose Method}} \\
        HOPformer~\cite{hopformer}
            & $50.4$ & $\underline{22.7}$ & $130.9$
            & $\underline{5.3}$ & $\underline{0.7}$ & $\underline{1.4}$
            & $\underline{9.5}$
            & $19.1$ & $35.8$ \\
        \midrule
        \multicolumn{10}{@{}l}{\textbf{Object-Pose + Hand-Object Pose Methods}} \\
        YOLO-6D-Pose$^\dagger$~\cite{maji2024yolo6d} + HOPformer~\cite{hopformer}
            & $\underline{23.9}$ & $\underline{22.7}$ & $\underline{47.6}$
            & $15.3$ & $0.8$ & $2.0$
            & $\underline{9.5}$ 
            & $53.1$ & $65.5$ \\
        \midrule
        \rowcolor{gray!8}
        \meth (\textit{ours})
            & $\mathbf{7.7}$ & $\mathbf{14.0}$ & $\mathbf{20.2}$
            & $\mathbf{2.4}$ & $\mathbf{0.4}$ & $\mathbf{0.8}$
            & $\mathbf{7.5}$
            & $\underline{58.1}$ & $\mathbf{71.4}$ \\
        \bottomrule
    \end{tabular}
    \end{adjustbox}
    \vspace{-12pt}
    \label{tab:oakink2_results}
\end{table*}

\mypara{Combining Object-Pose and Hand-Object Pose Methods}
We also pair the best HOP method, HOPformer~\cite{hopformer}, with two object-pose methods.
This tests simply combining the output of these methods.

Except for MegaPose, which is zero-shot, all learned baselines are trained and evaluated on the same train and test splits for both the datasets.

\subsection{Results}
\label{sec:results}

Unless otherwise mentioned, \meth and object-pose methods receive ground-truth BBOX of objects.
This allows us to avoid compounding errors from detections in the pose estimation results.
Object-pose methods additionally receive the object category, while \meth receives the BBOX only.

\label{sec:main_results}

\mypara{HOT3D~\cite{banerjee2024hot3d}}
\Cref{tab:all_object_results} compares \meth with multiple baselines on the HOT3D dataset.
\meth decreases contact error by $10.5$ mm over the best method and improves SR@$0.05$ by $11.6\%$. 
\meth predicts the best motion ($5.5$ mm MDev compared to the second best $10.6$ mm for~\cite{keypoint_transformer}).
\meth also places the objects better relative to the hands, with $6.0$ mm lower MRRPE$_{r/o}$ than the closest baseline.
While not a specialised hand pose estimator,
\meth's MPJPE ($10.3$ mm) is comparable to that of WiLoR ($10.1$ mm).

\mypara{OakInk2~\cite{OakInk2}} As training on OakInk2 is costly, we compare \meth with the best performing method of each category on HOT3D, YOLO-6D-Pose and HOPformer (\cref{tab:oakink2_results}).
\meth improves hand-object contact by $16.2$ mm and their placement by $27.4$ mm.
It places the hands $8.7$ mm better relative to each other compared to SOTA HOPformer.
It also beats HOPformer in hand pose prediction by $2$ mm.
Finally, \meth outperforms the specialised object-pose method~\cite{maji2024yolo6d} on SR@$0.10$ by $1.5\%$.

\Cref{tab:all_object_results} and \cref{tab:oakink2_results} demonstrate that naively combining multi-object pose methods with single-object hand-object pose methods is insufficient. Jointly estimating hands and all objects through query-conditioning 
gives lower contact and relative-position errors,
consistently across the datasets.

\mypara{Qualitative Results} We show qualitative comparisons of \meth with YOLO-6D-Pose and HOPformer on HOT3D and OakInk2 in \cref{fig:qualitative}.
\meth consistently gets better poses for both held and not-held objects and visible hands.
For example, the handle of the cup aligns with the ground-truth in \cref{fig:qualitative}b compared to~\cite{maji2024yolo6d}.
For held object, \eg coffee pot in \cref{fig:qualitative}a, \meth has superior hand contact compared to~\cite{hopformer}.
More qualitative results are in the \supmat.

\begin{figure}[t]
    \centering
    \includegraphics[width=\columnwidth]{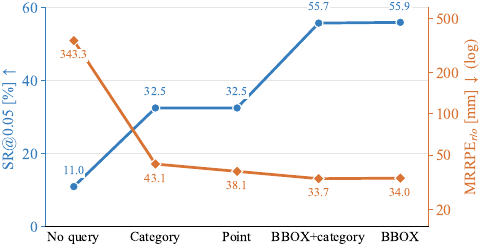}
    \caption{\textbf{\meth on different queries.}
    The same \meth model on the same test cases; only the query changes.
    SR@0.05 (left axis) and MRRPE$_{r/o}$ (right axis, log scale).
    }
    \vspace{-12pt}
    \label{fig:query_ablation}
\end{figure}

\begin{table}[t]
    \centering
    \caption{\textbf{Detection-based queries and hand crops on HOT3D.}
    GT query: if \textcolor{gray}{$\checkmark$}, GT BBOX, otherwise BBOX from YOLO-6D-Pose (for object-pose methods, their own detections); GT hand crops: if \textcolor{gray}{$\checkmark$}, GT hand boxes, otherwise WiLoR's detections.
    Grey rows are not ranked;
    \textbf{Bold}: best; \underline{underline}: second best
    }
    \vspace{-6pt}
    \footnotesize
    \setlength{\tabcolsep}{2pt}
    \begin{adjustbox}{max width=\columnwidth}
    \begin{tabular}{lcccccccc}
        \toprule
        \multirow{3}{*}{Method} & \multicolumn{2}{c}{Inputs} & \multicolumn{3}{c}{\shortstack{Contact and Relative Positions}} & Hand & \multicolumn{2}{c}{Object} \\
        \cmidrule(lr){2-3}\cmidrule(lr){4-6}\cmidrule(lr){7-7}\cmidrule(l){8-9}
        & \multirow{2}{*}{\shortstack{GT\\query}} & \multirow{2}{*}{\shortstack{GT\\hand\\crops}}
        & CDev & \multicolumn{2}{c}{MRRPE [$mm$] \ensuremath{\downarrow}} & MPJPE & \multicolumn{2}{c}{SR [\%] \ensuremath{\uparrow}} \\
        \cmidrule(lr){5-6}\cmidrule(l){8-9}
        & & & [$mm$] \ensuremath{\downarrow} & $r/l$ & $r/o$ & [$mm$] \ensuremath{\downarrow} & @0.05 & @0.1 \\
        \midrule
        \multicolumn{9}{@{}l}{\textbf{Object-Pose Methods + WiLoR~\cite{Potamias_2025_CVPR_wilor}}} \\
        CosyPose~\cite{labbe2020cosypose}
            & $\times$ & $\times$
            & $56.1$ & $48.8$ & $106.8$
            & $\mathbf{11.6}$
            & $21.9$ & $34.9$ \\
        PoET~\cite{jantos2023poet}
            & $\times$ & $\times$
            & $66.0$ & $48.8$ & $112.5$
            & $\mathbf{11.6}$
            & $17.6$ & $30.8$ \\
        YOLO-6D-Pose~\cite{maji2024yolo6d}
            & $\times$ & $\times$
            & $\underline{48.3}$ & $48.8$ & $\underline{88.2}$
            & $\mathbf{11.6}$
            & $\underline{44.3}$ & $\underline{57.4}$ \\
        GDRNPP~\cite{liu2025gdrnpp}
            & $\times$ & $\times$
            & $53.2$ & $48.8$ & $106.0$
            & $\mathbf{11.6}$
            & $38.4$ & $56.5$ \\
        TinyDETR-Pose~\cite{kuhn2026tinydetrpose}
            & $\times$ & $\times$
            & $118.0$ & $48.8$ & $219.1$
            & $\mathbf{11.6}$
            & $7.7$ & $14.8$ \\
        \midrule
        \rowcolor{gray!8}
        \meth (\textit{ours})
            & $\times$ & $\times$
            & $\mathbf{23.6}$ & $\mathbf{21.0}$ & $\mathbf{64.5}$
            & $\underline{12.7}$
            & $\mathbf{53.4}$ & $\mathbf{63.2}$ \\
        \meth \textcolor{gray}{\textit{(ours)}}
            & \textcolor{gray}{$\times$} & \textcolor{gray}{$\checkmark$}
            & \textcolor{gray}{$22.9$} & \textcolor{gray}{$19.0$} & \textcolor{gray}{$63.3$}
            & \textcolor{gray}{$10.3$}
            & \textcolor{gray}{$53.5$} & \textcolor{gray}{$63.3$} \\
        \meth \textcolor{gray}{\textit{(ours)}}
            & \textcolor{gray}{$\checkmark$} & \textcolor{gray}{$\checkmark$}
            & \textcolor{gray}{$9.9$} & \textcolor{gray}{$19.0$} & \textcolor{gray}{$34.0$}
            & \textcolor{gray}{$10.3$}
            & \textcolor{gray}{$55.9$} & \textcolor{gray}{$66.8$} \\
        \bottomrule
    \end{tabular}
    \end{adjustbox}
    \vspace{-12pt}
    \label{tab:fullauto_results}
\end{table}

\mypara{Detection-based queries and hand crops}
In \cref{tab:fullauto_results}, we use bounding box from a detector (YOLO-6D-Pose detections) as queries instead of ground-truth boxes along with WiLoR's hand detections.
\meth has the best SR@0.05 ($9.1$ points above YOLO-6D-Pose). %
It halves CDev compared to second best method and lowers MRRPE$_{r/o}$ by $23.7$ mm.
This shows that \meth effectively estimates hand and object poses when using detectors as queries.

\mypara{\meth on different queries}
In \cref{fig:query_ablation}, we compare the query types of \meth on the HOT3D test set.
Without a query, \meth cannot tell which object to estimate.
Category and Point locate the object nearly as well as BBOX, but have lower SR@0.05.
Adding the category to the BBOX gives similar results, so \meth does not need the category as an additional query type for known objects.

\subsection{Ablations and Analysis}
\label{sec:ablations}
\begin{table}[t]
    \centering
    \caption{\textbf{Ablations on HOT3D validation split.}
Rows starting with + add one change to the row above
}
    \vspace{-6pt}
    \footnotesize
    \setlength{\tabcolsep}{2pt}
    \begin{adjustbox}{max width=\columnwidth}
    \begin{tabular}{clcccc}
        \toprule
        & \multirow{2}{*}{Configuration} & CDev & MRRPE$_{r/o}$ & MPJPE & SR [\%] \ensuremath{\uparrow} \\
        & & [$mm$] \ensuremath{\downarrow} & [$mm$] \ensuremath{\downarrow} & [$mm$] \ensuremath{\downarrow} & @0.05 \\
        \midrule
        \multicolumn{6}{@{}l}{\textbf{Training targets}} \\
        (a) & Single object
            & $29.8$ & $159.1$ & $13.6$ & $19.4$ \\
        (b) & Every object
            & $21.8$ & $86.3$ & $11.0$ & $29.5$ \\
        \midrule
        \multicolumn{6}{@{}l}{\textbf{Losses and DINOv2 fine-tuning}} \\
        (c) & (b) + DINOv2 fine-tuning
            & $11.0$ & $37.3$ & $\mathbf{9.8}$ & $59.6$ \\
        (d) & (c) + contact correspondence loss
            & \underline{$10.2$} & $40.9$ & $10.2$ & $61.5$ \\
        (e) & (d) + separation loss
            & $\mathbf{10.1}$ & $38.2$ & \underline{$10.0$} & \underline{$61.9$} \\
        (f) & (e) + metric translation loss
            & $10.3$ & $\mathbf{33.2}$ & \underline{$10.0$} & $60.1$ \\
        \rowcolor{gray!8}
        (g) & (f) + rotation loss; \textbf{\meth (\textit{ours})}
            & $10.6$ & \underline{$33.4$} & $10.7$ & $\mathbf{62.4}$ \\
        \bottomrule
    \end{tabular}
    \end{adjustbox}
    \vspace{-6pt}
    \label{tab:ablation_components}
\end{table}

\begin{table}[t]
    \centering
    \caption{\textbf{Query conditioning ablation on HOT3D val. split}
}
    \vspace{-6pt}
    \footnotesize
    \setlength{\tabcolsep}{2pt}
    \begin{adjustbox}{max width=\columnwidth}
    \begin{tabular}{lcccc}
        \toprule
        \multirow{2}{*}{Configuration} & CDev & MRRPE$_{r/o}$ & MPJPE & SR [\%] \ensuremath{\uparrow} \\
        & [$mm$] \ensuremath{\downarrow} & [$mm$] \ensuremath{\downarrow} & [$mm$] \ensuremath{\downarrow} & @0.05 \\
        \midrule
        Concatenation (MLP) instead of cross-attention
            & $11.4$ & $42.5$ & $11.1$ & $54.1$ \\
        Without BBOX location
            & $\mathbf{10.5}$ & \underline{$34.5$} & $\mathbf{10.6}$ & \underline{$59.8$} \\
        \rowcolor{gray!8}
        \meth (\textit{ours})
            & \underline{$10.6$} & $\mathbf{33.4}$ & \underline{$10.7$} & $\mathbf{62.4}$ \\
        \bottomrule
    \end{tabular}
    \end{adjustbox}
    \vspace{-6pt}
    \label{tab:ablation_query}
\end{table}

\begin{table}[t]
    \centering
    \caption{\textbf{Objects in both hands in HOT3D.}
    Cases where an object is held by one hand while the other hand holds a different object.
    \meth and the object-pose methods receive the ground-truth box of each object, except the rows marked $^\dagger$, which use their own detections; $-$: not reported.
    \textbf{Bold}: best; \underline{underline}: second best
    }
    \vspace{-6pt}
    \footnotesize
    \setlength{\tabcolsep}{3.4pt}
    \begin{adjustbox}{width=\columnwidth}
    \begin{tabular}{lcccc}
        \toprule
        \multirow{2}{*}{Method} & \multirow{2}{*}{\shortstack{CDev {[}$mm$] \ensuremath{\downarrow}}} & \multirow{2}{*}{\shortstack{MRRPE$_{r/o}$\\{[}$mm$] \ensuremath{\downarrow}}} & \multicolumn{2}{c}{SR [\%] \ensuremath{\uparrow}} \\
        \cmidrule(l){4-5}
        & & & @0.05 & @0.1 \\
        \midrule
        \multicolumn{5}{@{}l}{\textbf{Object-Pose Methods + WiLoR~\cite{Potamias_2025_CVPR_wilor}}} \\
        CosyPose~\cite{labbe2020cosypose}
            & $31.7$ & $58.4$ & $19.0$ & $31.6$ \\
        MegaPose~\cite{labbe2022megapose} (zero-shot)
            & $38.8$ & $87.0$ & $23.6$ & $28.2$ \\
        PoET~\cite{jantos2023poet}
            & $27.3$ & $58.2$ & $17.8$ & $30.3$ \\
        YOLO-6D-Pose$^\dagger$~\cite{maji2024yolo6d}
            & $30.7$ & $64.0$ & $\underline{34.0}$ & $47.3$ \\
        GDRNPP~\cite{liu2025gdrnpp}
            & $\underline{24.4}$ & $\underline{47.4}$ & $32.0$ & $\underline{52.4}$ \\
        TinyDETR-Pose$^\dagger$~\cite{kuhn2026tinydetrpose}
            & $144.3$ & $182.0$ & $4.4$ & $7.8$ \\
        \midrule
        \multicolumn{5}{@{}l}{\textbf{Hand-Object Pose Methods}} \\
        KeypointTransformer~\cite{keypoint_transformer}
            & $-$ & $-$ & $8.8$ & $20.8$ \\
        ArcticNet-SF~\cite{fan2023arctic}
            & $55.4$ & $167.8$ & $3.1$ & $9.6$ \\
        JointTransformer~\cite{AbouZeid2023JointTransformer}
            & $65.3$ & $159.4$ & $3.9$ & $10.5$ \\
        UVHand~\cite{fan2024benchmarks}
            & $53.4$ & $160.9$ & $5.8$ & $13.6$ \\
        HOPformer~\cite{hopformer}
            & $40.2$ & $150.1$ & $8.1$ & $17.6$ \\
        \midrule
        \multicolumn{5}{@{}l}{\textbf{Object-Pose + Hand-Object Pose Methods}} \\
        YOLO-6D-Pose$^\dagger$ + HOPformer
            & $37.5$ & $65.2$ & $15.9$ & $29.1$ \\
        GDRNPP + HOPformer
            & $37.7$ & $54.4$ & $17.9$ & $32.1$ \\
        \midrule
        \rowcolor{gray!8}
        \meth (\textit{ours})
            & $\mathbf{8.3}$ & $\mathbf{22.3}$ & $\mathbf{52.2}$ & $\mathbf{69.3}$ \\
        \bottomrule
    \end{tabular}
    \end{adjustbox}
    \vspace{-12pt}
    \label{tab:both_hands_results}
\end{table}

\begin{table}[!t]
    \centering
    \caption{\textbf{Held and not-held objects in HOT3D.}
    \meth and the object-pose methods receive the ground-truth box of each object, except the rows marked $^\dagger$, which use their own detections
    }
    \vspace{-6pt}
    \footnotesize
    \setlength{\tabcolsep}{3.4pt}
    \begin{adjustbox}{width=\columnwidth}
    \begin{tabular}{lcccccc}
        \toprule
        \multirow{2}{*}{Method} %
        & \multicolumn{2}{c}{All} & \multicolumn{2}{c}{Held} & \multicolumn{2}{c}{Not-held} \\
        \cmidrule(lr){2-3}\cmidrule(lr){4-5}\cmidrule(l){6-7}
        & SR@0.05 & SR@0.1 & SR@0.05 & SR@0.1 & SR@0.05 & SR@0.1 \\
        \midrule
        \multicolumn{7}{@{}l}{\textbf{Object-Pose Methods}} \\
        CosyPose~\cite{labbe2020cosypose}
            & $23.0$ & $37.6$ & $21.7$ & $37.1$ & $22.4$ & $37.1$ \\
        MegaPose~\cite{labbe2022megapose} (zero-shot)
            & $32.1$ & $38.3$ & $26.2$ & $32.0$ & $33.6$ & $40.4$ \\
        PoET~\cite{jantos2023poet}
            & $19.6$ & $34.6$ & $18.9$ & $34.8$ & $20.6$ & $36.8$ \\
        YOLO-6D-Pose$^\dagger$~\cite{maji2024yolo6d}
            & $\underline{44.3}$ & $57.4$ & $\underline{42.4}$ & $58.1$ & $\underline{45.4}$ & $59.5$ \\
        GDRNPP~\cite{liu2025gdrnpp}
            & $40.8$ & $\underline{61.4}$ & $36.0$ & $\underline{58.2}$ & $43.3$ & $\underline{64.8}$ \\
        TinyDETR-Pose$^\dagger$~\cite{kuhn2026tinydetrpose}
            & $7.7$ & $14.8$ & $5.9$ & $12.2$ & $9.0$ & $17.0$ \\
        \midrule
        \multicolumn{7}{@{}l}{\textbf{Hand-Object Pose Methods}} \\
        KeypointTransformer~\cite{keypoint_transformer}
            & $8.7$ & $21.5$ & $17.7$ & $35.6$ & $5.7$ & $17.0$ \\
        ArcticNet-SF~\cite{fan2023arctic}
            & $5.4$ & $15.8$ & $3.6$ & $10.9$ & $5.6$ & $16.8$ \\
        JointTransformer~\cite{AbouZeid2023JointTransformer}
            & $5.9$ & $17.1$ & $5.9$ & $16.7$ & $5.6$ & $16.8$ \\
        UVHand~\cite{fan2024benchmarks}
            & $6.3$ & $17.2$ & $7.3$ & $17.4$ & $5.6$ & $16.8$ \\
        HOPformer~\cite{hopformer}
            & $9.7$ & $22.6$ & $21.8$ & $40.3$ & $5.8$ & $17.0$ \\
        \midrule
        \multicolumn{7}{@{}l}{\textbf{Object-Pose + Hand-Object Pose Methods}} \\
         YOLO-6D-Pose$^\dagger$ + HOPformer
            & $38.7$ & $52.5$ & $21.9$ & $40.4$ & $44.2$ & $58.3$ \\
         GDRNPP + HOPformer
            & $37.0$ & $56.8$ & $21.9$ & $40.5$ & $42.7$ & $64.0$ \\
        \midrule
        \rowcolor{gray!8}
        \meth (\textit{ours})
            & $\mathbf{55.9}$ & $\mathbf{66.8}$ & $\mathbf{55.4}$ & $\mathbf{69.4}$ & $\mathbf{57.6}$ & $\mathbf{67.9}$ \\
        \bottomrule
    \end{tabular}
    \end{adjustbox}
    \vspace{-12pt}
    \label{tab:heldsplit}
\end{table}

In \cref{tab:ablation_components}, we ablate \meth on the HOT3D validation split.

\mypara{Training on every object}
\label{sec:single_obj_abl}
Prior hand-object methods train on one object per image.
Training on every object instead lowers MRRPE$_{r/o}$ by $72.8$ mm and raises SR@0.05 by $10.1$ points, as the model learns to place all objects, not only the held one.

\mypara{Losses and fine-tuning}
\label{sec:loss_arc_ablations}
Fine-tuning DINOv2 gives the largest gain, halving CDev
and doubling SR@0.05.
The contact correspondence loss lowers CDev to $10.2$ mm and raises SR@0.05 by $1.9$ points but negatively impacts the pose of the object relative to the hand for not-held objects.
The separation loss, which keeps not-held objects away from the hands, fixes this and lowers MRRPE$_{r/o}$ by $2.7$ mm.
The metric translation loss, which gives not-held objects a depth signal, further improves hand object placement by $5.0$ mm.
Adding the rotation loss improves SR, which measures object's pose.
\meth with all losses combined has the best SR@0.05 ($62.4\%$), with a slight degradation in MPJPE ($+0.9$ mm) compared to the fine-tuned DINOv2 without the losses, but decreases MRRPE by $3.9$ mm.

\mypara{Query conditioning}
Replacing cross-attention with concatenation followed by an MLP worsens object's pose and placement by $8.3$ points and $9.1$ mm, respectively (\cref{tab:ablation_query}).
Removing the BBOX (position and size), added to the image crop as an input to the encoder, lowers SR as the crop alone cannot tell a small near object from a large far one.

\subsubsection{Analysis}

\meth is the first to predict all objects held in hand (typically two) as well as both held and not-held objects. 
To this end, we analyse \meth on the following two subsets.

\mypara{Objects in both hands}
In \cref{tab:both_hands_results}, we consider a HOT3D test set subset where each hand holds a different object ($2{,}356$ frames).
Hand-object pose methods assume only one object is held per image and thus consistently miss one of the two objects in this subset.
Combining methods does not solve this. 
YOLO-6D-Pose achieves $34\%$ SR@0.05 but when combined with HOPformer, performance drops to $15.9\%$.
In contrast, \meth's performance on the subset of objects in both hands is significantly higher ($52.2\%$) and only slightly lower than that of the full test set (by $3.7\%$).

\mypara{Held and not-held objects}
In \cref{tab:heldsplit}, we split the HOT3D test objects of \cref{tab:all_object_results} into held and not-held objects where feasible\footnote{Frames with missing GT 3D hands are excluded from Held/Not-Held splits in
\cref{tab:heldsplit}. `All' is thus not a weighted average of these columns.
}.
\meth performs well on both the sets, with similar gaps (+$13.0\%$ SR@0.05 for held objects over the second best method compared to +$12.2\%$ for not-held objects)
highlighting the efficacy of multi-object training.

\section{Conclusion}
This paper contributes to 3D hand-object pose estimation 
in two ways.
First, we propose \meth, which takes an image and an object query then estimates the poses of both hands and the queried object, whether held or not-held.
Second, our multi-object losses separate hands from not-held objects and improve held-object poses.
\meth achieves SOTA 
on two datasets, and provides a strong approach for estimating object poses in egocentric scenes.

\section*{Acknowledgements}
This work was supported by EPSRC Programme Grant Visual AI (EP/T028572/1).
S Bansal is supported by a Charitable Donation to UoB from Meta.
J Zhao is supported by a UoB-CSC Scholarship.
The authors acknowledge the use of resources provided by the Isambard-AI National AI Research Resource (AIRR). Isambard-AI is operated by the University of Bristol and is funded by the UK Government’s Department for Business, Innovation, Science and Trade (DBIST) via UK Research and Innovation; and the Science and Technology Facilities Council [ST/AIRR/I-A-I/1023]. 
We acknowledge the usage of GPU Node
hours granted as part of UoB Allocations ``4DWildVideos'' (Oct 2026 - Oct 2027) and ``Hand Object Interaction Reconstruction'' (Dec 2025 - Dec 2026), and AIRR Innovator project ``5D Hand-Object Interaction Modelling from In-the-wild Videos'' (Mar 2026 - Sep 2026).

The authors would like to thank Peter Lillistone, Wei-Hong Li, Ali Youssef, and Zhifan Zhu for their comments on the manuscript.

{
    \small
    \bibliographystyle{ieeenat_fullname}
    \bibliography{main}
}

\newcommand{\mTabHOT}{\ref{tab:all_object_results}}
\newcommand{\mTabOI}{\ref{tab:oakink2_results}}
\newcommand{\mTabDet}{\ref{tab:fullauto_results}}
\newcommand{\mTabBoth}{\ref{tab:both_hands_results}}
\newcommand{\mTabHeld}{\ref{tab:heldsplit}}
\newcommand{\mFigQual}{\ref{fig:qualitative}}
\newcommand{\mFigQuery}{\ref{fig:query_ablation}}
\newcommand{\mSecTrain}{\ref{sec:training_meth}}
\newcommand{\mSecQtypes}{\ref{sec:query_types}}
\newcommand{\mSecQcond}{\ref{sec:query_conditioning}}
\newcommand{\mSecImpl}{\ref{sec:implementation}}
\newcommand{\mSecData}{\ref{sec:dataset}}
\newcommand{\mSecBase}{\ref{sec:baselines}}

\clearpage
\maketitlesupplementary
\appendix
\setcounter{section}{0}
\renewcommand{\thesection}{\Alph{section}}
\setcounter{table}{0}
\renewcommand{\thetable}{S\arabic{table}}
\renewcommand{\theHtable}{S\arabic{table}}
\setcounter{figure}{0}
\renewcommand{\thefigure}{S\arabic{figure}}
\renewcommand{\theHfigure}{S\arabic{figure}}
\setcounter{equation}{0}
\renewcommand{\theequation}{S\arabic{equation}}
\renewcommand{\theHequation}{S\arabic{equation}}

This supplementary material gives additional results (\cref{sec:supp_qualitative}), implementation details (\cref{sec:supp_implementation}), details on the datasets (\cref{sec:supp_datasets}), the metrics (\cref{sec:supp_metrics}) and the baselines (\cref{sec:supp_baselines}), the limitations of \meth (\cref{sec:supp_limitations}), and additional related works (\cref{sec:supp_related}).

\section{Additional Results}
\label{sec:supp_qualitative}

\subsection{Additional Qualitative Results} 
\begin{figure*}[b]
    \centering
    \includegraphics[width=\textwidth]{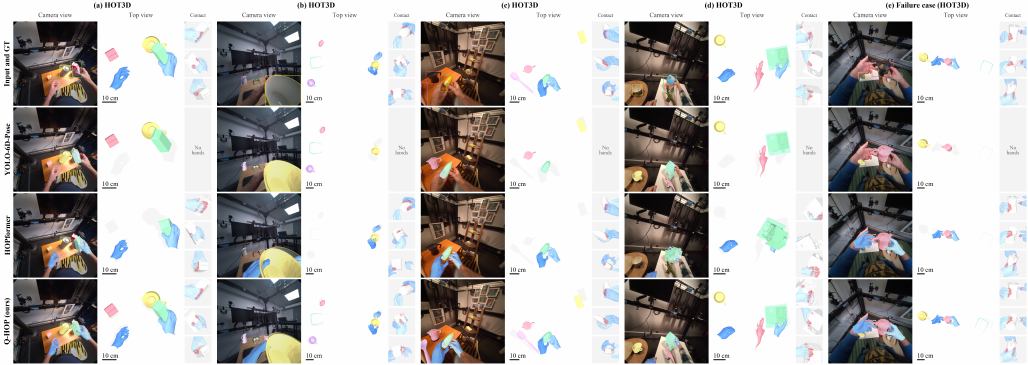}
    \caption{\textbf{Additional qualitative results on HOT3D~\cite{banerjee2024hot3d}.} (a-d) \meth gets similar object poses to ground-truth where baselines struggle. (e) \meth falls short when there is occlusion on the Aria glasses, which leads to misplacement.}
    \label{fig:supp_qual_hot3d}
\end{figure*}

\begin{figure*}[t]
    \centering
    \includegraphics[width=\textwidth]{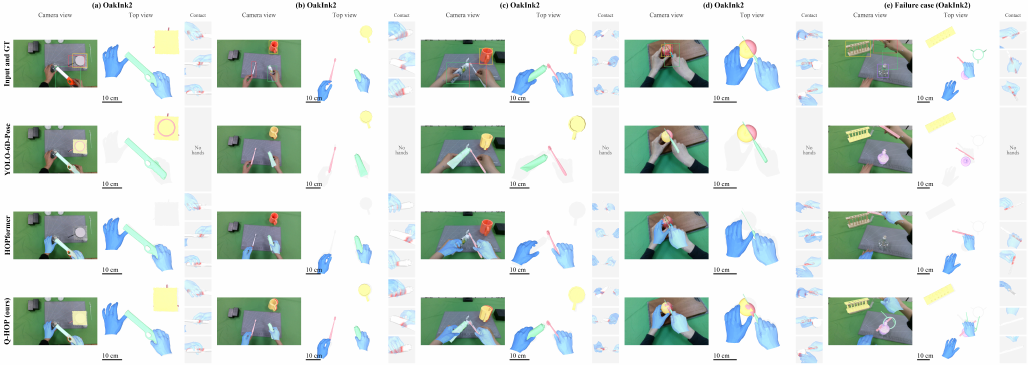}
    \caption{\textbf{Additional qualitative results on OakInk2~\cite{OakInk2}.} (a-d) \meth gets quite close to the ground-truth. In (a), even the sheet on the burner stand is placed correctly, unlike with YOLO-6D-Pose~\cite{maji2024yolo6d}.}
    \label{fig:supp_qual_oakink2}
\end{figure*}

\Cref{fig:supp_qual_hot3d} shows additional qualitative results on HOT3D~\cite{banerjee2024hot3d} in the same format as the main paper.
For (a-d), \meth predicts object poses similar to the ground-truth.
For \cref{fig:supp_qual_hot3d}(e), \meth misplaces the glasses due to occlusion by the right hand.
\Cref{fig:supp_qual_oakink2} shows additional qualitative results for the OakInk2 dataset~\cite{OakInk2}.
For (a-d), \meth predicts poses similar to ground-truth even for quite thin objects.

\begin{table*}[t]
    \centering
    \caption{\textbf{\meth on different queries on the HOT3D test set}, all metrics.
    The same \meth model on the same test objects; only the query changes.
    \textbf{Bold}: best; \underline{underline}: second best. No query row not ranked}
    \vspace{-6pt}
    \footnotesize
    \setlength{\tabcolsep}{3pt}
    \begin{adjustbox}{width=\textwidth}
    \begin{tabular}{lcccccccccc}
        \toprule
        \multirow{2}{*}{Query} & \multicolumn{3}{c}{Contact and Relative Positions} & \multicolumn{3}{c}{Motion} & Hand & \multicolumn{3}{c}{Object} \\
        \cmidrule(lr){2-4}\cmidrule(lr){5-7}\cmidrule(lr){8-8}\cmidrule(l){9-11}
        & CDev [$mm$] \ensuremath{\downarrow} & MRRPE$_{r/l}$ [$mm$] \ensuremath{\downarrow} & MRRPE$_{r/o}$ [$mm$] \ensuremath{\downarrow} & MDev [$mm$] \ensuremath{\downarrow} & ACC$_h$ \ensuremath{\downarrow} & ACC$_o$ \ensuremath{\downarrow} & MPJPE [$mm$] \ensuremath{\downarrow} & SR@0.05 [\%] \ensuremath{\uparrow} & SR@0.1 [\%] \ensuremath{\uparrow} & ADD-S AUC [\%] \ensuremath{\uparrow} \\
        \midrule
        No query & $227.1$ & $19.0$ & $343.3$ & $30.7$ & $0.8$ & $3.1$ & $10.2$ & $11.0$ & $21.4$ & $72.4$ \\
        Category & $11.5$ & $\mathbf{19.0}$ & $43.1$ & $7.4$ & $\mathbf{0.8}$ & $\underline{1.7}$ & $\mathbf{10.2}$ & $32.5$ & $47.9$ & $87.6$ \\
        Point & $10.7$ & $\mathbf{19.0}$ & $38.1$ & $\underline{7.1}$ & $\mathbf{0.8}$ & $2.1$ & $\mathbf{10.2}$ & $32.5$ & $47.7$ & $87.2$ \\
        BBOX + category & $\mathbf{9.8}$ & $\mathbf{19.0}$ & $\mathbf{33.7}$ & $\mathbf{5.5}$ & $\mathbf{0.8}$ & $\mathbf{1.1}$ & $\underline{10.3}$ & $\underline{55.7}$ & $\mathbf{66.9}$ & $\mathbf{91.6}$ \\
        \rowcolor{gray!8}
        BBOX (\meth, main tables) & $\underline{9.9}$ & $\mathbf{19.0}$ & $\underline{34.0}$ & $\mathbf{5.5}$ & $\mathbf{0.8}$ & $\mathbf{1.1}$ & $\underline{10.3}$ & $\mathbf{55.9}$ & $\underline{66.8}$ & $\underline{91.5}$ \\
        \bottomrule
    \end{tabular}
    \end{adjustbox}
    \vspace{-6pt}
    \label{tab:supp_query_full}
\end{table*}

\subsection{\meth on Different Queries}
\label{sec:supp_query_full}
\begin{figure*}[t]
    \centering
    \includegraphics[width=\textwidth]{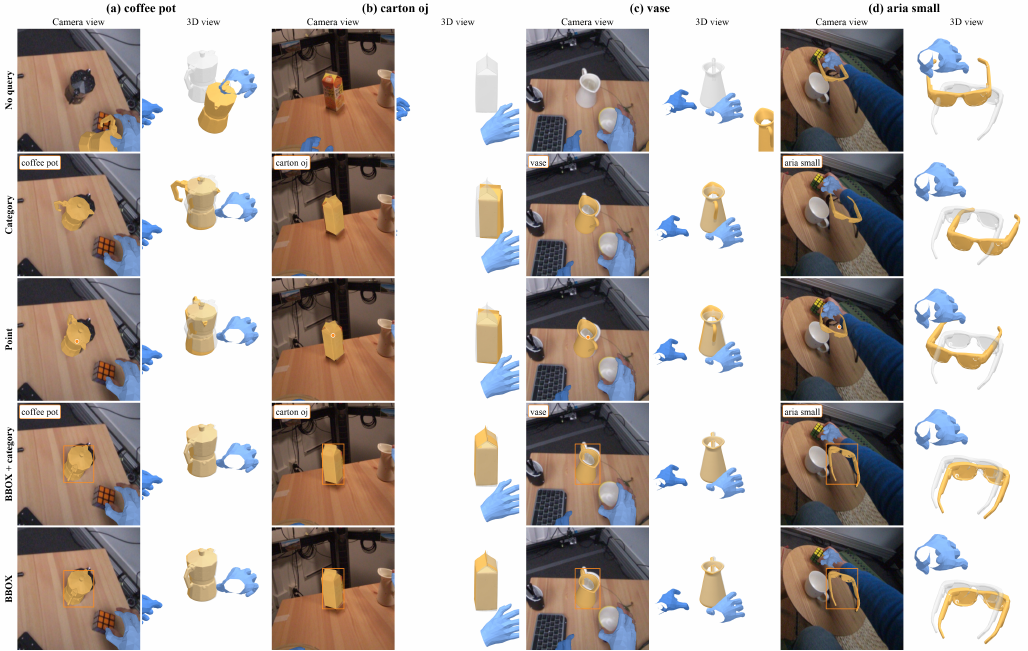}
    \caption{\textbf{\meth on different queries.} Top to bottom, various query types. Left to right, different objects in HOT3D. When no query is provided \meth clearly is unable to place the object. BBOX with and without Category performs similarly. For the vase (c), the placement is correct with every query, but the pose improves only with the BBOX queries. No query type places the small Aria glasses (d) perfectly.}
    \label{fig:supp_qual_queries}
\end{figure*}

\Cref{tab:supp_query_full} gives all metrics for the queries of Fig.~\mFigQuery{}, on the HOT3D test set, with the same \meth model.
Without a query, the hands are estimated as well as with a query (MPJPE $10.2$\,mm), but the object is not: MRRPE$_{r/o}$ is $343.3$\,mm and CDev is $227.1$\,mm.
BBOX with and without category performs similarly on object's pose and placement.
\Cref{fig:supp_qual_queries} shows the results of each query type, from top to bottom, for four HOT3D objects.

\subsection{Zero-Shot Test on Aria Digital Twin}
\label{sec:supp_adt}
Aria Digital Twin (ADT)~\cite{pan2023aria} records people in two indoor scenes with Aria glasses, the same device as HOT3D, and provides 6-DoF object poses and a motion-capture body skeleton with finger joints, but \textit{no} MANO hands.
We use it to test \meth zero-shot on an unseen dataset.

\mypara{Data}
Six ADT objects are also HOT3D objects: the bowl, the bamboo plate, the white mug, the vase, the wooden spoon, and the flask.
We take $20$ frames from one sequence of the apartment scene, $10$ frames $0.5$\,s apart around each of two moments: the wearer holds the spoon next to the bowl, and the wearer pours from the flask.
The query is the BBOX of the projected ground-truth mesh, as on HOT3D.

\mypara{Hands}
In ADT, the wearer wears motion-capture gloves, and WiLoR~\cite{Potamias_2025_CVPR_wilor} misses most of these hands.
We therefore take the hand boxes from the ground-truth motion-capture skeleton.
ADT has no MANO hand ground truth, so we do not evaluate the hands.

\begin{figure*}[!t]
    \centering
    \includegraphics[width=\textwidth]{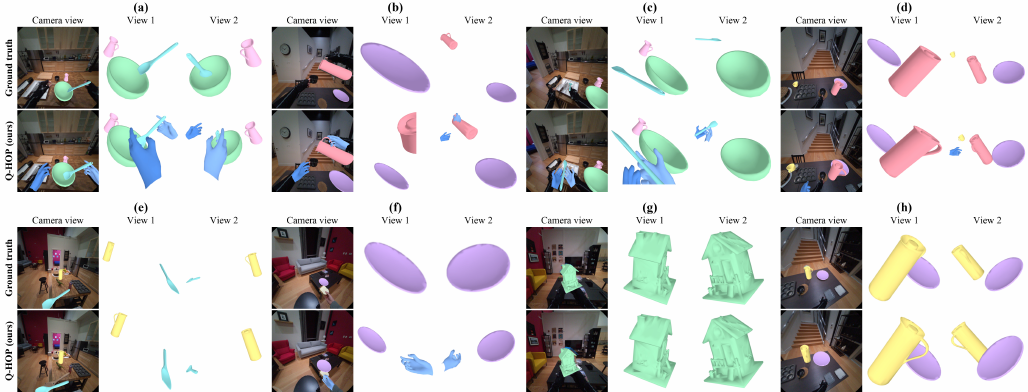}
    \caption{\textbf{Zero-shot results on Aria Digital Twin~\cite{pan2023aria}}. \meth predicts both hands and known objects from HOT3D in zero-shot manner on ADT. 
    \meth generates visually similar object poses compared to the ground-truth. Note that ADT does not provide MANO hand mesh.}
    \label{fig:supp_qual_adt}
\end{figure*}

\mypara{Results} \Cref{tab:supp_adt} contains quantitative results on ADT. \Cref{fig:supp_qual_adt} shows qualitative results of \meth on ADT.
\meth estimates object poses closer to ground-truth as can be seen in \cref{fig:supp_qual_adt}(a, d, g, and h).

\begin{table}[t]
    \centering
    \caption{\textbf{Zero-shot test on Aria Digital Twin (ADT).}
    \meth, trained on HOT3D only, with the BBOX query from the ground-truth box. ADT: $58$ objects in $20$ frames, hand crops from ground-truth skeleton boxes. HOT3D: test set (Tab.~\mTabHOT{} of the main paper).
    One row per dataset, not ranked}
    \vspace{-6pt}
    \footnotesize
    \setlength{\tabcolsep}{3pt}
    \begin{adjustbox}{width=\columnwidth}
    \begin{tabular}{lccc}
        \toprule
        Test set & SR@0.05 [\%] \ensuremath{\uparrow} & SR@0.1 [\%] \ensuremath{\uparrow} & ADD-S AUC [\%] \ensuremath{\uparrow}\\
        \midrule
        HOT3D (trained) & $55.9$ & $66.8$ & $91.5$\\
        ADT (zero-shot) & $30.3$ & $45.6$ & $84.4$\\
        \bottomrule
    \end{tabular}
    \end{adjustbox}
    \label{tab:supp_adt}
\end{table}

\label{sec:supp_query_following}

\section{Implementation Details}
\label{sec:supp_implementation}

\mypara{Architecture}
The image encoder takes the $224 \times 224$ image and gives $16 \times 16$ image tokens.
For the BBOX tokens, the crop window is cut from the full-resolution image, resized to $224 \times 224$ before the image encoder, which gives the $N = 256$ BBOX tokens.
The left hand crop is flipped before the hand encoder~\cite{Potamias_2025_CVPR_wilor,hopformer,pavlakos2024reconstructing_hamer}.
The decoder reduces its output to $39$ tokens for the regression heads~\cite{hopformer}.
The sinusoidal encoding $\gamma$ uses $F = 8$ frequencies, so $\gamma(x) \in \mathbb{R}^{2 + 4F}$ for a 2D point $x$.
The category table has $C = 33$ rows for HOT3D and $C = 106$ for OakInk2, plus the null row.

\mypara{Training}
We use the AdamW optimiser~\cite{Loshchilov2017DecoupledWD} with a weight decay of $0.01$.
The learning rate is $3 \times 10^{-5}$ for all parameters except the image encoder, which uses $3 \times 10^{-6}$ ($0.1\times$).
The learning rate rises linearly from $10^{-7}$ during the first $5\%$ of the steps and then follows a cosine decay to $10^{-7}$.
The batch of $192$ samples is $24$ samples per GPU on $4$ NVIDIA GH200 GPUs with gradient accumulation over $2$ steps.
We clip the gradient norm at $5$ and train with $32$-bit precision.
A training sample is used only for objects that are at least $25\%$ visible and whose projected BBOX has a square-root area of at least $80$ pixels at the native resolution.

\mypara{Crop windows}
During training, the crop window is a square of $1.2\times$ the longer side of the BBOX, at least $64$ pixels.
On half of the training crops, we jitter the crop window by up to $\pm 15\%$ in scale and $\pm 5\%$ in position.
At test time, the BBOX query uses the same window without jitter, from the ground-truth BBOX (all main results, unless stated otherwise).

\mypara{Augmentation}
We apply photometric augmentation (brightness, contrast, and saturation jitter of up to $\pm 30\%$, hue shift of up to $\pm 0.05$, Gaussian blur with probability $0.3$, and Gaussian noise), the same to the image and both hand crops.
We also apply in-plane rotation of up to $\pm 15^\circ$ and zoom of up to $\pm 15\%$, with the 3D targets transformed accordingly, and no flipping, which would swap the hands.

\subsection{Runtime}
\label{sec:supp_runtime}
We follow the timing protocol of HOPformer~\cite{hopformer}.
All timings use one NVIDIA GH200 120\,GB GPU, batch 1, and an end-to-end wall-clock timer with CUDA synchronisation before and after each forward pass.
Latency is given as P50 (median) and P95; throughput is the number of timed passes divided by their total time.
\Cref{tab:supp_runtime} gives the results for one forward pass of \meth with the BBOX query.

\begin{table}[t]
    \centering
    \caption{\textbf{Compute and runtime of one forward pass of \meth} (BBOX query, batch 1, one NVIDIA GH200 120\,GB).
    End-to-end wall-clock timings with CUDA synchronisation; $30$ warm-up and $300$ timed passes; inputs preloaded on the GPU. One row, not ranked}
    \vspace{-6pt}
    \footnotesize
    \setlength{\tabcolsep}{3pt}
    \begin{adjustbox}{max width=\columnwidth}
    \begin{tabular}{rrrrrr}
        \toprule
        Params & GFLOPs & Peak mem. & P50 & P95 & Throughput \\
        \midrule
        $1.8$B & $1781.4$ & $6.9$\,GiB & $94.3$\,ms & $94.8$\,ms & $10.6$ passes/s \\
        \bottomrule
    \end{tabular}
    \end{adjustbox}
    \vspace{-6pt}
    \label{tab:supp_runtime}
\end{table}

\mypara{Several queries per image}
The image tokens and the hand tokens do not depend on the query, so for an image with $K$ queries they are computed once and shared, and the decoder runs on all queries as one batch (Sec.~\mSecQcond{}); each BBOX query still encodes its own crop.
\Cref{tab:supp_runtime_k} compares $K$ separate forward passes with shared encoding.
With one query, shared encoding is slower ($108.3$ against $93.4$\,ms).
With six queries, it reduces the median latency from $563.2$ to $192.5$\,ms and the FLOPs from $10688.2$ to $4967.6$ GFLOPs; the peak memory is $7.0$\,GiB.
The $19.6$\,ms per additional query in Sec.~\mSecImpl{} of the main paper is the extra time of six queries with shared encoding over one forward pass of a single query, $(192.5 - 94.3)/5$ (\cref{tab:supp_runtime,tab:supp_runtime_k}).
Within shared encoding, each query after the first adds $(192.5 - 108.3)/5 = 16.8$\,ms.

\begin{table}[t]
    \centering
    \caption{\textbf{Separate forward passes against shared encoding} for images with $K$ BBOX queries (median latency per image, batch 1, one NVIDIA GH200).
    Each of the $300$ timed passes is one image; the first $K$ of its six queries are used.
    Speed-up: median of the per-image ratios. Shared (queries/s): $K$ times the images per second.
    Rows differ in $K$, not ranked}
    \vspace{-6pt}
    \footnotesize
    \setlength{\tabcolsep}{3pt}
    \begin{adjustbox}{max width=\columnwidth}
    \begin{tabular}{rrrrr}
        \toprule
        $K$ & Separate (ms) \ensuremath{\downarrow} & Shared (ms) \ensuremath{\downarrow} & Speed-up \ensuremath{\uparrow} & Shared (queries/s) \ensuremath{\uparrow} \\
        \midrule
        1 & $93.4$ & $108.3$ & $0.9\times$ & $9.2$ \\
        2 & $190.4$ & $127.8$ & $1.5\times$ & $15.7$ \\
        3 & $282.9$ & $139.8$ & $2.0\times$ & $21.4$ \\
        4 & $377.3$ & $159.5$ & $2.4\times$ & $25.1$ \\
        5 & $469.3$ & $162.6$ & $2.9\times$ & $30.8$ \\
        6 & $563.2$ & $192.5$ & $2.9\times$ & $31.2$ \\
        \bottomrule
    \end{tabular}
    \end{adjustbox}
    \vspace{-6pt}
    \label{tab:supp_runtime_k}
\end{table}

\subsection{Query Sampling}
\label{sec:supp_query_sampling}
If training used a single query type, the tokens of the other types would always hold their null embeddings, and the model could not use them at test time.
We therefore train one model on all query types: each time object $o_k$ of image $I$ is drawn, we sample a new query $q_k$ for it.
Each sampled query is built as follows:
\begin{enumerate*}
\item the location is none, the point $p_k$, or the BBOX $b_k$, each with probability $1/3$;
\item the category $c_k$ is always added when there is no location, since the query must identify $o_k$ (otherwise, the samples of an image would have the same input and different targets), and with probability $1/2$ otherwise;
\item a query with a point also includes the crop $I_k$ with probability $1/2$, a combination that is not one of the four query types.
\end{enumerate*}
With these probabilities, the category is given in $2/3$ of the training samples.
When a query is not given, its null embedding is used, so the model sees every query type during training, and any of them can select the object at test time.

\subsection{Weights and Hyper-parameters in Training Loss}
\label{sec:supp_total_loss}
Our training loss adds $\mathcal{L}_{\text{cc}}$, $\mathcal{L}_{\text{sep}}$, $\mathcal{L}_{\text{rot}}$, and $\mathcal{L}_{\text{trans}}$ (Sec.~\mSecTrain{}), each with its own weight, to standard supervision from~\cite{fan2023arctic,hopformer} on the MANO parameters, the 2D and 3D keypoints of the hands and of the object (taking the object's symmetries into account), the weak-perspective translations of the hands and the object and their offsets from the right hand, the contact deviation, and the object category.
\Cref{tab:supp_loss_weights} gives all loss terms and their weights.

\begin{table}[t]
    \centering
    \caption{\textbf{Loss terms and weights of \meth.} r, l: right and left hand.
    The rotation and metric translation losses supervise the object of every sample, held or not-held}
    \vspace{-6pt}
    \footnotesize
    \setlength{\tabcolsep}{3pt}
    \begin{tabular}{lc}
        \toprule
        Loss term & Weight \\
        \midrule
        \multicolumn{2}{@{}l}{\textbf{Multi-object scene losses (Sec.~\mSecTrain{} of the main paper)}} \\
        Contact correspondence $\mathcal{L}_{\text{cc}}$ & $3$ \\
        Separation $\mathcal{L}_{\text{sep}}$ & $2$ \\
        Rotation $\mathcal{L}_{\text{rot}}$ & $7.17$ \\
        Metric translation $\mathcal{L}_{\text{trans}}$ & $1.33$ \\
        \midrule
        \multicolumn{2}{@{}l}{\textbf{Hands}} \\
        MANO pose (r, l) & $10$, $10$ \\
        MANO shape (r, l) & $0.001$, $0.001$ \\
        2D keypoints (r, l) & $5$, $5$ \\
        3D keypoints (r, l) & $5$, $10$ \\
        Weak-perspective translation (r, l) & $1$, $1$ \\
        Offset of the left hand from the right hand & $1$ \\
        \midrule
        \multicolumn{2}{@{}l}{\textbf{Object}} \\
        2D keypoints & $1$ \\
        3D keypoints & $5$ \\
        Weak-perspective translation & $1$ \\
        Offset from the right hand & $1$ \\
        Articulation angle~\cite{fan2023arctic} (zero for rigid objects) & $1$ \\
        Category & $0.001$ \\
        \midrule
        Contact deviation~\cite{fan2023arctic} & $1$ \\
        \bottomrule
    \end{tabular}
    \vspace{-6pt}
    \label{tab:supp_loss_weights}
\end{table}

For $\mathcal{L}_{\text{cc}}$, we use $\tau = 1$\,cm, $\sigma = 5$\,mm, and $\eta_c = 2$\,mm.
For $\mathcal{L}_{\text{sep}}$, we use $m = 5$\,cm, $\epsilon = 3$\,mm, and $K_{\text{sep}} = 16$.
A hand holds $o_k$ when the grasp annotation of HOT3D assigns $o_k$ to that hand; on OakInk2, which has no grasp annotation, when the mesh of the hand is within $10$\,mm of the mesh of $o_k$ (the rule that selects the target object of the hand-object baselines, \cref{sec:supp_baselines}).
$\mathcal{L}_{\text{sep}}$ is applied to each valid hand that does not hold $o_k$; $\mathcal{L}_{\text{cc}}$ is applied to each valid hand with ground-truth vertices within $\tau$ of $o_k$, whether or not it holds $o_k$.
For $\mathcal{L}_{\text{rot}}$, the $N_s = 256$ surface points $\mathbf{s}_n$ are a farthest-point subset of $8{,}192$ points sampled uniformly on the surface of the canonical model.
The symmetries $\mathcal{S}_k$ are those of the object model information released with HOT3D~\cite{banerjee2024hot3d}; a continuous symmetry is sampled at $36$ rotations about its axis.
For $\mathcal{L}_{\text{trans}}$, we use $\eta_t = 2$\,cm, and the object centre is the centroid of the $N_s$ surface points.

\section{Datasets}
\label{sec:supp_datasets}

\subsection{Datasets Used}

\mypara{HOT3D~\cite{banerjee2024hot3d}}
This dataset consists of $425$ recordings using Project Aria~\cite{engel2023projectarianewtool} and Quest~3 devices, in simple pick-up and put-down actions and in scenarios resembling kitchen and office activities.
$19$ subjects manipulate up to $6$ of the $33$ objects per recording, and hand and object motion is captured by a motion-capture system.
As the Quest~3 recordings have no RGB images, we use the RGB stream of the Aria recordings with released ground truth: $104$ sequences from $7$ subjects, split at the sequence level into $82$ training, $11$ validation, and $11$ test sequences, so that all $7$ subjects appear in every split.
We undistort each RGB frame to a pinhole camera and rotate it upright, which gives $1408 \times 1408$ images.
A test case is an object that is at least $25\%$ visible and whose projected BBOX has a square-root area of at least $80$ pixels at this resolution.
\Cref{tab:supp_dataset_stats} gives the number of images and test cases (objects) of each split.

\mypara{OakInk2~\cite{OakInk2}}
This dataset consists of bimanual hand-object manipulation in complex daily task completion.
It contains $627$ sequences ($4.01$M frames over four views) in which $9$ subjects manipulate $75$ objects in four scenarios.
We utilise the egocentric view from this dataset together with MANO~\cite{MANO:SIGGRAPHASIA:2017} hand annotations and the $106$ object models of the release (some objects are annotated as moving parts, \eg a bottle cap and its body).
We adopt the official sequence-level splits yielding $431$ training, $39$ validation, and $157$ test sequences, and use the same rule as on HOT3D to select the objects.

\begin{table}[t]
    \centering
    \caption{\textbf{Dataset statistics.}
    Images: images with at least one annotated object. Objects: (image, object) pairs that satisfy the visibility and size rule. Statistics, not ranked}
    \vspace{-6pt}
    \footnotesize
    \setlength{\tabcolsep}{3pt}
    \begin{adjustbox}{max width=\columnwidth}
    \begin{tabular}{llrrrr}
        \toprule
        Dataset & Split & Sequences & Subjects & Images & Objects \\
        \midrule
        HOT3D   & train & $82$  & $7$ & $225{,}900$ & $823{,}504$ \\
                & val   & $11$  & $7$ & $33{,}231$  & $135{,}644$ \\
                & test  & $11$  & $7$ & $32{,}451$  & $128{,}266$ \\
        \midrule
        OakInk2 & train & $431$ & $-$ & $693{,}909$ & $2{,}454{,}099$ \\
                & val   & $39$  & $-$ & $55{,}207$  & $167{,}753$ \\
                & test  & $157$ & $-$ & $239{,}422$ & $775{,}354$ \\
        \bottomrule
    \end{tabular}
    \end{adjustbox}
    \vspace{-6pt}
    \label{tab:supp_dataset_stats}
\end{table}

\mypara{Held and not-held objects}
In Tab.~\mTabHeld{}, an object is \emph{held} when a hand with valid 3D ground truth is within $3$\,mm of it ($26{,}504$ of the $128{,}266$ HOT3D test objects), and \emph{not-held} when both hands have valid 3D ground truth and both are more than $3$\,mm from it ($47{,}183$ objects).
For the other $54{,}579$ objects, a hand has no valid 3D ground truth and does not hold the object, so we cannot tell whether the object is held; they are counted only in the All column.

\mypara{Objects in both hands}
The subset of Tab.~\mTabBoth{} of the main paper has the $2{,}356$ HOT3D test images in which the two hands hold different objects.
It has $4{,}585$ test objects that are held in these images ($2{,}309$ in the right hand and $2{,}276$ in the left hand).

\subsection{Other Datasets Considered}
\label{sec:supp_datasets_considered}
To train and evaluate \meth, a dataset must give
\begin{enumerate*}
\item egocentric RGB images;
\item the 3D pose of both hands;
\item the 6-DoF pose and the model of several objects in each image, held or not-held;
and \item the annotations must align with the egocentric images.
\end{enumerate*}
\Cref{tab:supp_datasets_considered} lists the datasets we considered and why we do not use them.
Only HOT3D (Aria) and OakInk2 satisfy all the requirements.
We use Aria Digital Twin, which has no MANO hand annotations, for a zero-shot test (\cref{sec:supp_adt}).

\begin{table}[t]
    \centering
    \caption{\textbf{Datasets considered for training and evaluating \meth}, and the reason why we do not use them}
    \vspace{-6pt}
    \footnotesize
    \setlength{\tabcolsep}{3pt}
    \begin{tabular}{p{0.36\linewidth}p{0.56\linewidth}}
        \toprule
        Dataset & Reason \\
        \midrule
        HOT3D (Aria)~\cite{banerjee2024hot3d} & Used (Sec.~\mSecData{} of the main paper). \\
        OakInk2~\cite{OakInk2} & Used (Sec.~\mSecData{} of the main paper). \\
        \midrule
        HOT3D (Quest~3)~\cite{banerjee2024hot3d} & No RGB images (grayscale only). \\
        ARCTIC (egocentric)~\cite{fan2023arctic} & One articulated object per sequence. \\
        H2O~\cite{kwon2021h2o} & One object pose per image. \\
        EPIC-Contact~\cite{hopformer} & One object per image; other objects are not annotated. \\
        HOI4D~\cite{HOI4D} & Right hand only; one object. \\
        DexYCB~\cite{dexycb}, HO-3D~\cite{hampali2020honnotate} & Third-person views only. \\
        Aria Digital Twin~\cite{pan2023aria} & No MANO hand pose annotations or hand meshes; used for a zero-shot qualitative evaluation in \cref{sec:supp_adt}. \\
        TACO~\cite{liu2024taco} & Annotations offset in the egocentric images (\cref{sec:supp_taco}). \\
        HO-Cap~\cite{wang2025hocap} & Annotations offset in the egocentric images during head motion; $21$ of the $64$ sequences are bimanual (\cref{sec:supp_hocap}). \\
        \bottomrule
    \end{tabular}
    \vspace{-6pt}
    \label{tab:supp_datasets_considered}
\end{table}

\mypara{TACO and HO-Cap}
\label{sec:supp_taco}\label{sec:supp_hocap}
TACO~\cite{liu2024taco} and HO-Cap~\cite{wang2025hocap} offer rich hand and object annotations that align well with their third-person cameras.
In our projections into their egocentric frames, we observed offsets in TACO, and in HO-Cap during head motion, where estimating the headset pose is particularly challenging, as also noted by the HO-Cap authors (Sec.~4.5 of~\cite{wang2025hocap}).
Since our training and evaluation need pixel-accurate targets in the egocentric view, we leave these datasets for future work.

\section{Metrics}
\label{sec:supp_metrics}

All metrics are computed per test object (an image and a queried object) and averaged over the test objects where ground truth is available.
\begin{itemize}
    \item \textbf{CDev} [mm]: for the hand vertices that are within $3$\,mm of the object in the ground truth, the mean distance from the predicted hand vertex to the nearest vertex of the predicted object mesh.
    We use the nearest predicted vertex, not the vertex that is nearest in the ground truth as in~\cite{fan2023arctic}, so the metric does not depend on the symmetries of the object. 
    \item \textbf{MRRPE$_{r/l}$} [mm]: error of the position of the left wrist relative to the right wrist, for images where both hands are valid.
    \textbf{MRRPE$_{r/o}$} [mm]: error of the position of the object centroid (mean of its vertices) relative to the right wrist, for images where the right hand is valid.
    \item \textbf{MDev} [mm] and \textbf{ACC$_{h/o}$} [m/s$^2$]: as in~\cite{fan2023arctic}, computed on per-object tracks.
    A track has all test objects of one object in one sequence, ordered by frame and split where the frames are not consecutive.
    MDev uses the contact windows of at least $15$ frames.
    \item \textbf{MPJPE} [mm]: mean error of the $21$ MANO joints after aligning the wrists.
    \item \textbf{SR@$\alpha$} [\%]: fraction of the object vertices whose error is below $\alpha$ times the object diameter, after aligning the predicted and ground-truth centroids (the root alignment of Sec.~\mSecData{} of the main paper). SR does not take the symmetries of the object into account.
    \item \textbf{ADD-S@$\alpha$} [\%]: fraction of the objects whose ADD-S error~\cite{xiang2018posecnn}, after aligning the centroids, is below $\alpha$ times the object diameter. ADD-S takes the symmetries into account.
    \textbf{ADD-S AUC} [\%] is the area under the ADD-S@$\alpha$ curve for $\alpha$ from $0.01$ to $0.20$, in steps of $0.01$; \textbf{SR AUC} is the same for SR@$\alpha$.
\end{itemize}
SR and ADD-S align the centroids, so they measure the rotation and the shape of the posed object but not its placement; the placement is measured by MRRPE$_{r/o}$ and CDev.
For a method that detects the objects itself (marked $^\dagger$ in the main paper), an object that it misses counts as a failure for SR and ADD-S, and takes the per-class constant pose (PCP) for CDev and MRRPE$_{r/o}$.
\Cref{tab:supp_thresholds} gives SR@$\alpha$ and ADD-S@$\alpha$ at all thresholds for the rows of Tab.~\mTabHOT{} of the main paper.
At the loose thresholds, the image-free baselines reach high values (\eg $82.8\%$ SR@0.5 for PCP, against $89.6\%$ for \meth), so we report SR at $0.05$ and $0.1$ in the main paper.

\begin{table*}[t]
    \centering
    \caption{\textbf{SR@$\alpha$, SR AUC, ADD-S@$\alpha$ and ADD-S AUC on the HOT3D test set} for the rows of Tab.~\mTabHOT{} of the main paper.
    \meth and the object-pose methods receive the ground-truth box of each object, except the rows marked $^\dagger$, which use their own detections.
    \textbf{Bold}: best; \underline{underline}: second best among the learned methods}
    \vspace{-6pt}
    \footnotesize
    \setlength{\tabcolsep}{3pt}
    \begin{adjustbox}{width=\textwidth}
    \begin{tabular}{lcccccccccccccc}
        \toprule
        \multirow{2}{*}{Method} & \multicolumn{7}{c}{SR [\%] \ensuremath{\uparrow}} & \multicolumn{7}{c}{ADD-S [\%] \ensuremath{\uparrow}} \\
        \cmidrule(lr){2-8}\cmidrule(l){9-15}
        & @0.03 & @0.05 & @0.1 & @0.2 & @0.3 & @0.5 & AUC & @0.03 & @0.05 & @0.1 & @0.2 & @0.3 & @0.5 & AUC \\
        \midrule
        \multicolumn{15}{@{}l}{\textbf{Image-Free Baselines}} \\
        Constant object pose (COP) & $1.8$ & $4.5$ & $13.9$ & $33.3$ & $49.5$ & $76.6$ & $15.4$ & $3.4$ & $22.8$ & $79.5$ & $95.6$ & $99.6$ & $100.0$ & $64.0$ \\
        Per-class constant pose (PCP) & $2.2$ & $5.5$ & $16.2$ & $38.9$ & $57.2$ & $82.8$ & $18.0$ & $3.5$ & $24.7$ & $82.2$ & $98.3$ & $99.9$ & $100.0$ & $66.2$ \\
        Random rotation (RR) & $0.3$ & $0.9$ & $3.4$ & $12.8$ & $26.2$ & $57.3$ & $4.7$ & $0.1$ & $1.2$ & $30.6$ & $92.4$ & $98.8$ & $100.0$ & $40.8$ \\
        Obj Centre + PCP Rot & $2.2$ & $5.5$ & $16.2$ & $38.9$ & $57.2$ & $82.8$ & $18.0$ & $3.5$ & $24.7$ & $82.2$ & $98.3$ & $99.9$ & $100.0$ & $66.2$ \\
        \midrule
        \multicolumn{15}{@{}l}{\textbf{Object-Pose Methods}} \\
        CosyPose~\cite{labbe2020cosypose} & $13.7$ & $23.0$ & $37.6$ & $52.7$ & $64.1$ & $84.5$ & $35.2$ & $33.3$ & $73.4$ & $\underline{95.1}$ & $99.4$ & $\underline{99.9}$ & $\mathbf{100.0}$ & $82.0$ \\
        MegaPose~\cite{labbe2022megapose} (zero-shot) & $27.2$ & $32.1$ & $38.3$ & $46.8$ & $55.6$ & $74.8$ & $37.2$ & $39.2$ & $53.3$ & $74.5$ & $97.0$ & $99.7$ & $\mathbf{100.0}$ & $71.4$ \\
        PoET~\cite{jantos2023poet} & $11.7$ & $19.6$ & $34.6$ & $53.2$ & $65.9$ & $86.2$ & $33.3$ & $31.5$ & $68.2$ & $93.0$ & $99.3$ & $\underline{99.9}$ & $\mathbf{100.0}$ & $80.3$ \\
        YOLO-6D-Pose$^\dagger$~\cite{maji2024yolo6d} & $\underline{31.7}$ & $\underline{44.3}$ & $57.4$ & $66.7$ & $72.8$ & $83.3$ & $53.0$ & $\underline{57.8}$ & $\underline{82.9}$ & $91.1$ & $92.1$ & $92.1$ & $\underline{92.2}$ & $82.7$ \\
        GDRNPP~\cite{liu2025gdrnpp} & $23.2$ & $40.8$ & $\underline{61.4}$ & $\underline{73.8}$ & $\mathbf{79.4}$ & $\mathbf{89.7}$ & $\underline{54.9}$ & $43.8$ & $78.1$ & $\underline{95.1}$ & $\underline{99.7}$ & $\mathbf{100.0}$ & $\mathbf{100.0}$ & $\underline{83.8}$ \\
        TinyDETR-Pose$^\dagger$~\cite{kuhn2026tinydetrpose} & $4.2$ & $7.7$ & $14.8$ & $23.8$ & $30.1$ & $39.4$ & $14.3$ & $10.8$ & $34.1$ & $46.6$ & $48.3$ & $48.4$ & $48.4$ & $39.4$ \\
        \midrule
        \multicolumn{15}{@{}l}{\textbf{Hand-Object Pose Methods}} \\
        KeypointTransformer~\cite{keypoint_transformer} & $3.9$ & $8.7$ & $21.5$ & $44.6$ & $61.9$ & $85.0$ & $22.5$ & $7.2$ & $33.2$ & $86.7$ & $98.4$ & $99.7$ & $\mathbf{100.0}$ & $69.7$ \\
        ArcticNet-SF~\cite{fan2023arctic} & $2.2$ & $5.4$ & $15.8$ & $38.0$ & $56.2$ & $81.8$ & $17.5$ & $3.5$ & $24.2$ & $82.7$ & $98.0$ & $99.8$ & $\mathbf{100.0}$ & $66.1$ \\
        JointTransformer~\cite{AbouZeid2023JointTransformer} & $2.5$ & $5.9$ & $17.1$ & $39.9$ & $58.0$ & $82.9$ & $18.7$ & $3.9$ & $25.6$ & $83.6$ & $98.2$ & $99.8$ & $\mathbf{100.0}$ & $66.8$ \\
        UVHand~\cite{fan2024benchmarks} & $2.7$ & $6.3$ & $17.2$ & $39.1$ & $56.8$ & $81.7$ & $18.7$ & $4.4$ & $26.4$ & $82.0$ & $98.2$ & $99.8$ & $\mathbf{100.0}$ & $66.5$ \\
        HOPformer~\cite{hopformer} & $4.6$ & $9.7$ & $22.6$ & $44.8$ & $61.5$ & $84.4$ & $23.3$ & $8.9$ & $35.3$ & $87.5$ & $98.7$ & $\underline{99.9}$ & $\mathbf{100.0}$ & $70.6$ \\
        \midrule
        \multicolumn{15}{@{}l}{\textbf{Object-Pose + Hand-Object Pose Methods}} \\
        YOLO-6D-Pose$^\dagger$~\cite{maji2024yolo6d} + HOPformer~\cite{hopformer} & $27.1$ & $38.7$ & $52.5$ & $63.8$ & $71.2$ & $83.5$ & $48.7$ & $51.5$ & $78.9$ & $90.9$ & $93.4$ & $93.7$ & $93.8$ & $81.8$ \\
        GDRNPP~\cite{liu2025gdrnpp} + HOPformer~\cite{hopformer} & $21.0$ & $37.0$ & $56.8$ & $69.8$ & $76.8$ & $88.5$ & $51.0$ & $40.4$ & $75.8$ & $94.6$ & $99.6$ & $\underline{99.9}$ & $\mathbf{100.0}$ & $83.0$ \\
        \midrule
        \rowcolor{gray!8}
        \meth (\textit{ours}) & $\mathbf{42.8}$ & $\mathbf{55.9}$ & $\mathbf{66.8}$ & $\mathbf{73.9}$ & $\underline{79.1}$ & $\underline{89.6}$ & $\mathbf{62.1}$ & $\mathbf{70.9}$ & $\mathbf{93.7}$ & $\mathbf{98.4}$ & $\mathbf{99.8}$ & $\mathbf{100.0}$ & $\mathbf{100.0}$ & $\mathbf{91.5}$ \\
        \bottomrule
    \end{tabular}
    \end{adjustbox}
    \vspace{-6pt}
    \label{tab:supp_thresholds}
\end{table*}

\section{Baselines}
\label{sec:supp_baselines}

\subsection{Shared Data and Evaluation Pipeline}

\mypara{Data}
All methods use the same split of HOT3D as \meth (\cref{sec:supp_datasets}) and the same undistorted, rotated $1408 \times 1408$ RGB images; no method sees the original fisheye images.
As training on OakInk2 is costly, on OakInk2 we train only the best performing method of each category on HOT3D, YOLO-6D-Pose and HOPformer, on the same split and objects as \meth (\cref{sec:supp_datasets}), with the HOT3D settings.
The 2D box of each object is the box of the projected object mesh at the ground-truth pose, clipped to the image, as for the BBOX query of \meth.

\mypara{Scoring}
Predictions of every method are  scored by the same evaluation code as \meth, on the same $128{,}266$ HOT3D and $775{,}354$ OakInk2 test objects.

\mypara{Boxes and detections}
\meth receives the ground-truth BBOX of each object, and the object-pose methods that take boxes (CosyPose, MegaPose, PoET, and GDRNPP) receive the ground-truth box and category of each object.
YOLO-6D-Pose and TinyDETR-Pose are one-stage methods that cannot take boxes, so they and the combined methods built on them use their own detections, marked $^\dagger$.
Per image, detections below the confidence threshold are removed.
The remaining detections receive a box by projecting the object mesh at the predicted pose and clipping it to the image, exactly as the ground-truth boxes are built.

\mypara{Hands for object-pose methods}
Object-pose methods do not predict hands, so we predict the hands of each test image with WiLoR~\cite{Potamias_2025_CVPR_wilor}.
WiLoR receives the same hand crops as \meth, around the ground-truth hand masks, and its hands are placed in the camera frame with the conversion released with WiLoR and the intrinsics of the image.
The hands are predicted once per image and used for all objects of the image.

\mypara{Hand-object pose methods}
Jointly with both hands, these methods predict one object per image.
We train them with one target object per image: the object held in the HOT3D grasp annotation (the right hand's object when the two hands hold different objects); when no object is held, the object whose mesh is closest to a valid MANO joint of either hand.
OakInk2 has no grasp annotation, so there an object is held when the mesh of a hand with valid ground truth is within $10$\,mm of it (a looser threshold than the $3$\,mm of the held and not-held split; it is used only to select the target object).
At test time, the object predicted by the method is evaluated on the target object of the image, and every other test object of the image receives the pose of Obj Centre + PCP Rot.

\mypara{Image-free baselines}
At the projection of the centre of the BBOX through the camera intrinsics, Obj Centre + PCP Rot places the object at the median depth of the queried category in the training split, with the PCP rotation of the category.
For the hands, all image-free baselines use the Constant Hand Pose (CHP) of Sec.~\mSecBase{} of the main paper.

\mypara{Combining object-pose and hand-object pose methods}
A combined method uses the hands of HOPformer for all objects of the image, the object predicted by HOPformer on the target object of the image (as above), and the pose of the object-pose method on every other test object.
For YOLO-6D-Pose, an object that it misses takes the PCP pose and counts as a failure for SR and ADD-S.

\subsection{Excluded Methods}
\label{sec:supp_excluded}
Not every method that we considered is reported; \cref{tab:supp_excluded} lists the others and the reason for excluding these methods as baselines.

\begin{table*}[t]
\centering
\caption{\textbf{Methods considered and not reported in Tabs.~\mTabHOT{} and~\mTabOI{} of the main paper}, and the reason}
\vspace{-6pt}
\footnotesize
\begin{tabular}{p{0.42\textwidth}p{0.52\textwidth}}
\toprule
Method & Reason \\
\midrule
\multicolumn{2}{@{}l}{\textbf{Hand-object pose methods}}\\
H2OTR~\cite{cho2023h2otr}, QORT-Former~\cite{ismayilzada2025qort} & No training code (inference only). \\
H2O pose network~\cite{kwon2021h2o}, H+O~\cite{tekin2019ho} & No public code for the method. \\
AmbiguousHands~\cite{ambiguoushands}, DIGIT~\cite{digit} & The public code estimates hands only; the version with the object, used in the ARCTIC challenge~\cite{fan2024benchmarks}, is not public. \\
THOR-Net~\cite{aboukhadra2023thornet} & Predicts object keypoints and a template mesh, not a pose of the CAD model; a pose needs an extra fitting step outside the method. \\
HOISDF~\cite{qi2024hoisdf}, HFL-Net~\cite{lin2023hflnet}, DMA~\cite{wang2023dma}, Hasson \etal~\cite{hasson2019joint}, UniHOPE~\cite{wang2025unihope} & One hand only. \\
ArtiBoost~\cite{yang2022artiboost} & Synthesises training data; evaluated with one hand only. \\
\midrule
\multicolumn{2}{@{}l}{\textbf{Object-pose methods}}\\
SSD-6D~\cite{kehl2017ssd6d} & No training code. \\
T6D-Direct~\cite{amini2021t6ddirect}, YOLOPose~\cite{amini2022yolopose}, MOTPose~\cite{periyasamy2024motpose}, 3PT~\cite{kalra2026threept}, CRT-6D~\cite{castro2023crt6d} & No public code. \\
DOPE~\cite{tremblay2018dope}, HccePose(BF)~\cite{wang2025hccepose} & One network per object (\eg. this requires excessively training $33$ different networks for HOT3D). \\
Coupled Iterative Refinement~\cite{lipson2022coupled} & Trains only a refiner; its detector and first-pose models are those of CosyPose, which we report. \\
GigaPose~\cite{nguyen2024gigaPose}, FoundPose~\cite{ornek2024foundpose} & Need a segmentation mask of each object, which the box input does not provide. \\
FoundationPose~\cite{wen2024foundationpose} & Needs depth (RGB-D input). \\
GFreeDet~\cite{liu2025gfreedet} & Model-free 2D detection: needs onboarding images of each object and does not output a pose. \\
SAM~3D Objects~\cite{sam3dteam2025sam3d3dfyimages} & Needs a segmentation mask of each object; reconstructs a new shape and does not output a pose for a known object. \\
DetAny3D~\cite{zhang2025detany3d}, WildDet3D~\cite{huang2026wilddet3d} & Promptable 3D detection; output a 3D box rather than pose. \\
PoseCNN~\cite{xiang2018posecnn}, SingleShotPose~\cite{tekin2018singleshot}, EfficientPose~\cite{bukschat2020efficientpose}, EPOS~\cite{hodan2020epos}, DPOD~\cite{zakharov2019dpod}, YOLOv5-6D-Pose~\cite{viviers2024yolov5sixd} & Code for older software versions; porting and validating it was outside our scope. \\
\bottomrule
\end{tabular}
\label{tab:supp_excluded}
\end{table*}

\section{Limitations}
\label{sec:supp_limitations}

\mypara{Known object models}
In \meth, the pose of the model of the queried object is estimated, from a known set of object models, as model-based object pose methods do.
A new object needs its model and training images.

\mypara{Single images}
Lastly, \meth estimates each image separately; it does not use the previous images of a video, and its motion metrics come from per-image predictions.

\section{Additional Related Works}
\label{sec:supp_related}

\mypara{6D Object Pose Estimation}
Optimisation-based methods match rendered templates~\cite{hinterstoisser2012model,hodan2015detection}, match local features or point-pair features~\cite{lowe2004distinctive,collet2011moped,drost2010model}, or fit the pose to 2D-3D correspondences with PnP and RANSAC~\cite{fischler1981ransac,lepetit2009epnp,brachmann2014learning,brachmann2016uncertainty}.
3PT~\cite{kalra2026threept} detects, segments and estimates the pose of objects with one model.
Several methods for unseen objects need depth~\cite{lin2023sam,caraffa2024freeze,wen2024foundationpose}, and model-free methods replace the CAD model with reference videos to detect unseen objects~\cite{liu2025gfreedet}.
These methods find the objects with a detector or a set of learned queries, or they need a 2D detection or a mask of each object, and they do not estimate hands.

\mypara{3D Hand Pose Estimation}
Various works have studied estimating 3D hand pose from a single RGB image over many years~\cite{ohkawa:ijcv23,simon2017hand,cai:eccv18,iqbal2018hand,Mueller2018ganerated,ge20193d,boukhayma20193d,9008830,kulon2020weakly,zhou:cvpr20}.
Methods regress the parameters of the MANO model~\cite{MANO:SIGGRAPHASIA:2017} or mesh vertices directly~\cite{lin2021end}, and dedicated architectures address two interacting hands~\cite{moon:eccv20,digit,li2022interacting,lee2023im2hands} and egocentric views~\cite{ambiguoushands,liu:cvpr24,han2022umetrack}.
With large training sets~\cite{zimmermann2019freihand,moon:eccv20,dexycb,fan2023arctic,banerjee2024hot3d}, transformer models such as HaMeR~\cite{pavlakos2024reconstructing_hamer}, WiLoR~\cite{Potamias_2025_CVPR_wilor} and HandOS~\cite{chen2025handos} reconstruct hands robustly in diverse scenes, video methods recover hand motion in world coordinates~\cite{zhang2025hawor,ye2025predicting}, and SAM~3D Body~\cite{yang2026sam3dbody} recovers the full body, including the hands, with optional keypoint and mask prompts.
These methods do not estimate objects.
\meth uses the WiLoR encoder to extract hand tokens, as HOPformer~\cite{hopformer} does, and predicts the hands together with the pose of a queried object.

\mypara{Hand-Object Pose Estimation}
Estimating one hand and one object, H+O~\cite{tekin2019ho} predicts hand keypoints, the object pose, the object class and the action in a single network, and later work uses photometric consistency~\cite{Hasson2020photometric}, temporal semi-supervision~\cite{liu2021semi}, graph convolutions~\cite{tse2022collaborative}, synthetic data~\cite{yang2022artiboost}, attention or feature sharing between the hand and object branches~\cite{wang2023dma,lin2023hflnet}, signed distance fields~\cite{qi2024hoisdf}, a shared model for hand-only and hand-object images~\cite{wang2025unihope}, and occlusion-aware masked modelling~\cite{yang2026genhoi}.
For two hands, H2OTR~\cite{cho2023h2otr} decodes hand and object queries with a deformable DETR, QORT-Former~\cite{ismayilzada2025qort} reduces these queries for real-time inference, and THOR-Net~\cite{aboukhadra2023thornet} reconstructs two hands and the object with graph transformers.
A second line of work reconstructs the object shape without a CAD model~\cite{ye2022s,ye2023diffusion,ye2023ghop,prakash20243d,chen2025hort,huang2022reconstructing,hampali2023hand,zhang2024moho,liu2025easyhoi,fan2024hold,sam3dteam2025sam3d3dfyimages}, and recent video methods reconstruct hand-object interaction in world coordinates: WHOLE~\cite{ye2026whole} recovers both hands and one object, given its template, from a SLAM-registered egocentric clip by guided diffusion, EgoGrasp~\cite{fu2026egograsp} reconstructs both hands and several objects without templates, with foundation models and diffusion priors, and Zhu~\etal~\cite{zhu2025reconstructing} reconstruct an object along its interaction timeline.
The joint single-image hand-object methods above predict one manipulated object, fixed by the dataset or by preprocessing, and do not estimate the pose of not-held objects.
SAM~3D Objects~\cite{sam3dteam2025sam3d3dfyimages} reconstructs any object designated by a mask, but it predicts no hands and does not register a known CAD model.
The video methods run offline, and WHOLE also needs camera poses, masks and the template of the object.

\mypara{Hand-Object Datasets and Evaluation}
Years of research have produced 3D hand-object datasets, most of them synthetic~\cite{hasson2019joint} or recorded in the lab with markers, magnetic sensors or multi-view fitting~\cite{garcia2018first,hampali2020honnotate,brahmbhatt2020contactpose,dexycb,kwon2021h2o,yang2022oakink,HOI4D,fan2023arctic,OakInk2,liu2024taco}, and recent datasets use head-mounted devices~\cite{banerjee2024hot3d,wang2025hocap,rim2026show3d} or annotate in-the-wild images~\cite{cao2021reconstructing} and egocentric video~\cite{hopformer}.
Their hand-object benchmarks score the manipulated object, for example with the success rate, CDev, MRRPE and MDev of ARCTIC and the HANDS'23 challenge~\cite{fan2023arctic,fan2024benchmarks}.
Several datasets annotate more than the held object.
DexYCB~\cite{dexycb} annotates every object on the table and reports object pose separately for static and grasped objects, but evaluates only grasped objects in its other 6D object pose experiments; HO-Cap~\cite{wang2025hocap} annotates the several objects of each scene; HOT3D~\cite{banerjee2024hot3d} annotates all objects of a recording, held or not held, but evaluates hand tracking and object pose as separate tasks, and its images are part of the BOP-H3 object pose benchmark for unseen objects~\cite{nguyen2024bop}, which scores objects without hands.
Object pose datasets recorded from the egocentric view, such as EgoXtreme~\cite{yoon2026egoxtreme}, do not annotate hands.
We use the object annotations of HOT3D and OakInk2 to evaluate every eligible object, held or not held, together with both hands, and we add image-free baselines that show what each metric rewards without perception.

\mypara{Identifying the Object of Interest}
On 2D images, hand-object detectors find the object that each hand touches: 100DOH~\cite{shan2020understanding} predicts the contact state of each hand and a box for the object in contact, Hands23~\cite{cheng2023towards} and HOI-DETR~\cite{darkhalil2026hoidetr} add second objects that a held tool touches, and VISOR~\cite{darkhalil2022epic} annotates hand-object relations in egocentric video.
These methods select the object by contact.
The visual query tasks of Ego4D~\cite{grauman2022ego4d} instead give an image crop of an object and ask for its last occurrence in a video, as a 2D box or as a 3D displacement from the camera.
\meth takes the target as a query (a Point, a Category, a BBOX, or a BBOX with its Category), returns the 6-DoF pose of the object together with the pose of both hands, and the target does not need to be in contact.

\mypara{Promptable Perception}
Using one encoding of an image, SAM~\cite{kirillov2023segment} decodes masks for each point, box or mask prompt, SAM~2~\cite{ravi2024sam} extends this to video, and SEEM~\cite{zou2023seem} and SAM~3~\cite{carion2026sam3} add text and exemplar prompts.
Open-set detectors find the objects that a text or visual prompt describes~\cite{kamath2021mdetr,liu2024groundingdino,jiang2024trex2,zang2022ovdetr,rana2023dynamite}.
In 3D, SAM~3D~Objects~\cite{sam3dteam2025sam3d3dfyimages} reconstructs the shape and layout of one object from a mask prompt, PromptHMR~\cite{wang2025prompthmr} recovers a human mesh from box, mask and text prompts, DetAny3D~\cite{zhang2025detany3d}, WildDet3D~\cite{huang2026wilddet3d} and Mono3DVG~\cite{zhan2024mono3dvg} predict 3D boxes from box, point or language prompts, and QueryArt~\cite{werby2026queryart} estimates the articulation of the object part at a 2D query point.
For 6D object pose, POPE~\cite{fan2024pope} estimates the relative pose of an object given one reference image, Oryon~\cite{corsetti2024oryon} estimates the pose of an object named by a text prompt between two RGB-D images, and Any6D~\cite{lee2025any6d}, UNOPose~\cite{liu2025unopose} and One2Any~\cite{liu2025one2any} estimate the pose of a novel object relative to one RGB-D reference image.
Separate promptable models for bodies and objects~\cite{yang2026sam3dbody,sam3dteam2025sam3d3dfyimages} can be run on the same image, but they are not trained jointly and do not register a known CAD model.

\end{document}